\documentclass[11pt,letterpaper]{article}
\usepackage[T1]{fontenc}
\usepackage{lmodern}
\usepackage[margin=1in]{geometry}
\usepackage{amsmath,amssymb,amsthm,array}
\usepackage{microtype}
\usepackage[round,authoryear]{natbib}
\usepackage[hidelinks,bookmarksnumbered]{hyperref}
\hypersetup{pdftitle={One Slot for Delayed Expert Feedback: Calibrating Requests with Duration Signals},
  pdfauthor={Chen Jia},pdfsubject={Online learning with delayed feedback},
  pdfkeywords={prediction with expert advice, delayed feedback, selective observation, regret}}
\newtheorem{theorem}{Theorem}
\newtheorem{lemma}[theorem]{Lemma}
\newtheorem{corollary}[theorem]{Corollary}
\title{One Slot for Delayed Expert Feedback:\\ Calibrating Requests with Duration Signals}
\author{Chen Jia\\{\normalsize\href{mailto:jiachenwestlake@gmail.com}{\texttt{jiachenwestlake@gmail.com}}}}
\date{}
\newcommand{\E}{\mathbb E}
\newcommand{\PP}{\mathbb P}
\newcommand{\eff}{D_{\mathrm{eff}}}
\newcommand{\ip}[2]{\langle #1,#2\rangle}
\newcommand{\HH}{H_{\eta}}
\newcommand{\harm}{\mathsf H}
\begin{document}
\maketitle

\begin{abstract}
A learner predicts every round but can wait for only one loss vector at a time. After each prediction, a service compares the same random cutoff with two quantities: today's delay and a known count of earlier rounds whose delays have not expired, whether requested or not. Moving the second answer from just before to just after the request decision changes minimax regret from \(\Theta(\sqrt T)\) to \(\Theta(\sqrt{T(1+s)})\). This holds for two experts, total delay at most \(T\), positive delays in at most \(s\) dyadic ranges, and cutoffs drawn independently with tail \(1/(1+k)\) at integers \(k\ge0\). One input distribution witnesses both rates for each \(T,s\). Which rounds count matters when a few waits are very long. If only rounds within their age limits count and both answers come early, one policy guarantees \(O(|S|+\sqrt{(T+D_{\bar S})\ln K})\) for every set \(S\) without knowing \(S\) or \(T\). Here \(K\) is the number of experts and \(D_{\bar S}\) counts waiting time outside \(S\) within the horizon. On streams where at most \(\sqrt T\) exceptions leave \(D_{\bar S}\le T\), counting \emph{all} unexpired rounds instead costs \(\Theta(\sqrt{T\log(2T)})\) for two experts even with both answers early.
\end{abstract}

\section{A capacity question for delayed prediction}

Once a learner requests a loss vector, it cannot take the request back. While it waits, it must still predict, but it cannot ask for another vector. Can a service help the learner decide when to use its one slot, without disclosing the delay?

Who chooses the question matters. A learner can ask ``Will today's vector return within \(b\) rounds?'' and choose \(b\) to suit the backlog. A fixed code instead names a delay class chosen in advance. Our main comparison uses neither: the \emph{service} draws a cutoff and sends two yes-or-no answers. The second compares the cutoff to a count the learner already knows. Its value is what it says about the \emph{same cutoff} used for the first answer. In five rounds the two answers together can certify an immediate return; delaying the second raises the best expected regret from \(19/20\) to \(1\) on the same input law (Appendix~\ref{app:toy-law}).

We ask two questions about that second answer. How much does it help if it arrives before the learner commits the slot rather than just after? And should the service count an old round whose vector might not return until long after play ends? Section~\ref{sec:main-results} compares the two timings on the same law of inputs, then shows why discarding old rounds \emph{from the count}, but not from the regret, changes the answer.

The proof must account for which losses the learner has already seen when it makes a request. Dividing an observed loss by its probability of observation gives an unbiased estimate for each fixed expert. The same need not hold for the learner's loss: a free slot today is evidence about which earlier vectors were requested. Our scheduler draws tentative proposals even when the slot is busy. This lets us reconstruct the prediction history conditional on a request and bound the resulting bias (Section~\ref{sec:coupling}).

\section{Problem setting}\label{sec:model}

\subsection{Predictions, requests, and deliveries}
There are \(K\ge2\) experts and \(T\) rounds. Before play an oblivious environment fixes the entire stream of loss vectors \(\ell_t\in[0,1]^K\) and integer delays \(d_t\ge0\). The learner knows \(K\); whether it knows \(T\) or any part of the delay schedule is specified in each result. It predicts a distribution \(x_t\) in the probability simplex \(\Delta_K\), incurring loss \(\ip{x_t}{\ell_t}\). A request buys the \emph{whole} vector, not just the loss of one expert. The incurred scalar loss is not revealed separately.

A slot holds an actual request throughout the inclusive interval \([t,t+d_t]\). A request cannot be canceled, paused, or retried; declining means the vector will never be seen. With capacity \(C\), at most \(C\) of these intervals may overlap on \emph{every} realization, not just in expectation. Except when we explicitly compare capacities, \(C=1\). Storing past messages or delivered vectors uses no slot.

The following order defines the \emph{post-decision-report} protocols:
\begin{enumerate}
\item \textbf{Predict.} Choose \(x_t\) from the history through the end of round \(t-1\), using private randomness if desired.
\item \textbf{Observe the signal.} Depending on the protocol, receive the answer to a learner-chosen query \(d_t\le b\), a known finite code \(f(d_t)\) fixed across rounds and horizons, or the service bit \(Y_t=\mathbf1\{d_t\le Q_t\}\). The two-bit services also send \(W_t(h_t)=\mathbf1\{Q_t\ge h_t\}\), now in the \emph{early} version or in step 3 in the \emph{late} version. Both use the same cutoff \(Q_t\) as \(Y_t\).
\item \textbf{Commit.} Request \(\ell_t\) or decline; decline if no slot is free. Immediately \emph{after} this decision the learner receives any late bit and, in the post-decision-report family, the exact \(d_t\). Signals and reports are sent even when the learner has to decline.
\item \textbf{Receive notices and vectors.} At the end of round \(t\), learn every index \(i\) with \(i+d_i=t\). The notice includes \(\ell_i\) only if round \(i\) was requested. Exact duration reports, when available, let the learner compute the notices locally.
\end{enumerate}

For example, if \(d_1=1\), requesting on round 1 forces a decline on round 2. The vector arrives at the end of round 2 and can first affect prediction 3. Declining on round 1 leaves the slot free on round 2; the learner still gets index 1's expiry notice at the same time, but never sees \(\ell_1\). Thus an \emph{open index} need not be an occupied slot. Even a requested zero-delay vector arrives too late to affect its own round's prediction.

Theorems~\ref{thm:private} and~\ref{thm:anytime} also allow \emph{signals with expiry notices}: omit the exact report in step 3, retaining the specified signal and all the notices. In the \emph{expiry-only} baseline there is no signal either. A constant code with reports therefore gives more information than expiry-only. In the \emph{announced} baseline \(d_t\) is known before prediction. Bit counts refer to incoming duration signals, not outgoing questions or exact reports.

\subsection{Regret and the delay budget}
The comparator is the best single expert on \emph{all} rounds, not the best expert on the requested or delivered rounds. Write \([T]=\{1,\ldots,T\}\) and
\[
 R_T=\sum_{t=1}^T\ip{x_t}{\ell_t}-\min_{j\le K}\sum_{t=1}^T\ell_t(j),
 \qquad \delta_t=\min\{d_t,T-t\},\qquad \eff=\sum_{t=1}^T\delta_t .
\]
The raw total delay is \(D=\sum_{t\le T}d_t\). In contrast, \(\eff\) counts only the waiting steps inside the horizon; clipping a delay in this sum never brings its delivery forward or releases a slot. For an input class \(\mathcal I\), minimax expected regret means
\[
 \inf_{\pi\ \mathrm{legal}}\ \sup_{(d,\ell)\in\mathcal I}
       \E_{\pi,Q}\bigl[R_T\bigr] .
\]
Here \(\pi\) respects the protocol and the pathwise slot bound. On a fixed input the expectation is over the learner's randomization and any service cutoffs. Some lower bounds give the learner the unordered delay list and even the law from which the input was drawn; neither reveals its realized order or losses. For announced delays, \(M_C(T,K,B)\) denotes this value for \(\eff\le B\) and public \(T,K,B\). An anytime upper bound uses one policy for every deterministic endpoint; we do not assert a guarantee at a data-dependent stopping time.

\subsection{What does the second bit test?}
The open rounds are \(A_t=\{i<t:i+d_i\ge t\}\), including declines. Fix one of two counting rules. The first uses their total number \(\sigma_t=|A_t|\). The second counts an open round only while its age is at most its limit \(c_i\). Starting at \(V_0=4\Lambda\), \(\Lambda=\max\{1,\ln K\}\), it sets
\[
c_t=\left\lfloor\sqrt{V_{t-1}/(4\Lambda)}\right\rfloor,\qquad
n_t=|\{i\in A_t:t-i\le c_i\}|,\qquad V_t=V_{t-1}+1+n_t .
\]
Both counts use only \(K\) and notices through round \(t-1\). Reaching an age limit never frees an occupied slot. To see what the service adds, suppose the chosen count is \(h_t=1\). On receiving \(Y_t=1\) and \(W_t(1)=0\), the learner knows \(d_t\le Q_t<1\), so the integer delay is zero. The first yes alone cannot certify this. The second answer is useful not because the count was unknown, but because it tests the same cutoff.

\subsection{Preliminaries and prior work}\label{sec:prelim}
In delayed prediction, a loss may be missing from today's history but still enter tomorrow's update \citep{weinberger2002,joulani2016}. In label-efficient prediction, an unqueried label is never observed \citep{cesabianchi2005}. Delay scheduling combines these two features: requesting today can also make it impossible to observe a \emph{different} round tomorrow. For varying announced delays, \citet[Thm.~10, Table~6]{ryabchenko2025} obtain the total-delay rate with logarithmically many hard slots. That is a sufficient capacity, not a lower bound. We ask how little information suffices when the learner has only one irrevocable slot. Our results concern full expert loss vectors, not bandit feedback or general convex losses.

A second distinction concerns skipping. Bounds for delayed bandits can compare with the cost of removing a set of exceptional delays in hindsight \citep{thune2019,zimmert2020}. In delayed convex optimization, a learner can also flag overdue rounds online \citep{ryabchenko2026reduction}. In our protocol notices can support such a flag, but they cannot recover an unrequested loss or release a pending request. The set \(S\) in our bound is a comparison made \emph{after} play: the policy need not identify \(S\), and the losses on \(S\) still count. Section~\ref{sec:related} compares the precise capacity and feedback assumptions.

\section{Main results}\label{sec:main-results}

First fix the counting rule and change only when the service sends its second answer. The relevant measure of delay diversity is the number of dyadic ranges containing a positive delay, not how often a delay occurs in each range.

\begin{theorem}[When does the second bit arrive?]\label{thm:private}
Take two experts and one irrevocable slot. At a deterministic endpoint \(T\), suppose \(D\le T\) and positive delays occupy at most \(s\) ranges \([2^j,2^{j+1})\), \(0\le s\le\lfloor\log_2(T+1)\rfloor\). Every index signals expiry. The rates hold with or without exact reports after each decision. Fix either service, \(h_t=n_t\) throughout or \(h_t=\sigma_t\) throughout. Draw independent cutoffs \(Q_t\) with \(\PP(Q_t\ge k)=1/(1+k)\) for integers \(k\ge0\). Always send \(Y_t\) before commitment. The minimax expected regret is
\[
\begin{array}{ll}
 \Theta(\sqrt T) & \text{if \(W_t(h_t)\) arrives before the request decision},\\
 \Theta(\sqrt{T(1+s)}) & \text{if \(W_t(h_t)\) arrives just after it}.
\end{array}
\]
For each service and timing one policy works without \(T,D,s\) or the delay list. For each \(T,s\), one public law on complete loss and delay sequences gives all four lower bounds in expectation. Every draw has the same delay multiset and is independent of the learner and service coins. The learner may know \(T\), the list and the law, but not the draw. The constants are universal. Seeing \(Y_t,Q_t\) early gives the first rate; seeing only \(Y_t\) gives the second.
\end{theorem}

Thus the two timings have the same order if \(s\) is bounded. They separate when the number of delay scales grows: an early answer can guide today's request, whereas a late answer can guide only future requests.

\begin{theorem}[Hindsight skipping]\label{thm:anytime}
Every index signals expiry. Before commitment, either receive \(Y_t,W_t(n_t)\), or draw \(b_t\in\{-1,0,\ldots,c_t\}\) with \(\PP(b_t\ge k)=1/(1+n_t+k)\) for \(0\le k\le c_t\) and propose on a yes to \(d_t\le b_t\). Each protocol admits a policy that needs only \(K\) in advance, no exact reports, and at most one slot on every path. For every fixed stream and deterministic \(T\), with \(D_{\bar S}=\sum_{t\in[T]\setminus S}\delta_t\) and a universal \(c\),
\[
 \E R_T\le c\min\!\left\{T,\ \min_{S\subseteq[T]}
 \left[|S|+\sqrt{(T+D_{\bar S})\ln K}\right]\right\}.
\]
\end{theorem}

\paragraph{When do the two counts differ?}
Let \(\mathcal H_T\) be the streams admitting some \(S\) with
\(|S|\le\sqrt T\) and \(D_{\bar S}\le T\). The learner is not told \(S\).
The first row below budgets every delay; the second permits a few long exceptions.

\begin{table}[ht]\centering
\caption[Minimax expected regret for two experts and one slot]{Minimax expected regret: two experts, one slot, up to constants. Each row has one public law for all four orders at fixed \(T\) (and \(s\) in row one). All indices signal expiry, even declines. Dropping the late bit preserves its rates but, without exact reports, can \hyperref[app:late-value]{raise regret on a fixed law (p.~\pageref*{app:late-value})}.}\label{tab:timing-count}
\begin{tabular}{@{}lcccc@{}}\hline
 & \multicolumn{2}{c}{Age count} & \multicolumn{2}{c}{Total count}\\
Input class & Early & Late & Early & Late\\ \hline
\(D\le T\), at most \(s\) scales & \(\sqrt T\) & \(\sqrt{T(1+s)}\) & \(\sqrt T\) & \(\sqrt{T(1+s)}\)\\
\(\mathcal H_T\) & \(\sqrt T\) & \(\sqrt{T\ln(2T)}\) & \(\sqrt{T\ln(2T)}\) & \(\sqrt{T\ln(2T)}\)\\ \hline
\end{tabular}\end{table}

Theorem~\ref{thm:private} gives row one; Theorem~\ref{thm:anytime} gives the early age bound in row two.
A first-bit policy pays at most
\(O(|S|+\sqrt{(T+D_{\bar S})\ln K\,(1+\ln T)})\) for every \(S\)
(Appendix~\ref{app:one-bit-hindsight}). The logarithm does not multiply the
number of exceptions. To see why it cannot be removed in the other three cells,
Appendix~\ref{app:padded} uses a \emph{different} law: a public zero-loss prefix
is still being counted long after the learner could have declined it. For large \(T\) this law has \(D>T\);
no law in the first row can make the early total count that costly.

\section{Proposal calibration and the one-slot scheduler}\label{sec:sampler}

Let \(e_t=t+\delta_t\). Form the set of earlier intervals still covering \(t\), whether or not they were proposed or tracked. For the announced-duration algorithm set
\[
 A_t=\{i<t:e_i\ge t\},\quad \sigma_t=|A_t|,\quad
 a_t=\frac1{1+\delta_t+\sigma_t},\quad
 q_t=\prod_{i\in A_t}(1-a_i),\quad p_t=a_tq_t .
\]
Draw an independent \(Z_t\sim\operatorname{Bernoulli}(a_t)\). Request exactly when
\begin{equation}\label{eq:admit}
 U_t=Z_t\prod_{i\in A_t}(1-Z_i)=1 .
\end{equation}
With \(d=(1,1,0)\), the proposal probabilities are \(1/2,1/3,1/2\). If the first two rounds propose, the second uses no slot and returns no vector. Its proposal still blocks round 3, although the slot is free.

Let \(\HH(v)_j=\exp(-\eta v_j)/\sum_k\exp(-\eta v_k)\).
For analysis define \(g_s=U_s\ell_s/p_s\) even if the true delivery occurs after the horizon. The predictor itself uses only arrived information:
\begin{equation}\label{eq:predict}
 O_t=\{s<t:s+d_s<t\},\qquad L_t=\sum_{s\in O_t}g_s,\qquad x_t=\HH(L_t).
\end{equation}
Only the proposal is needed before commitment. If notices recover the proposal probabilities at expiry, we can revise the weights at each prediction. In the quadratic cost \(\mathfrak P_T\) below, the observation term stays the same and the replay term grows by at most a factor of two (Appendix~\ref{app:notices}).

Why two costs? Weighting by \(1/p_t\) corrects each expert's loss, not the loss of a prediction that used past requests. The second cost bounds this bias for independent proposals. Section~\ref{sec:coupling} shows what to check for other schedulers.

\begin{theorem}[Proposal complexity]\label{lem:calibration}
Use \eqref{eq:admit} and \eqref{eq:predict}, allowing proposals while busy. On each fixed input let proposals be independent, with means \(a_t>0\) computable from the reports available just after decision \(t\). If \(q_*=\min_t q_t>0\), one slot suffices and, for fixed \(\eta>0\),
\begin{equation}\label{eq:proposal-cost}
 \E R_T\le\frac{\ln K}{\eta}+
 \min\!\left\{\eta\,\mathfrak P_T,\ \sum_t\left(1-q_t+\frac{\eta}{2a_t}\right)\right\},
\end{equation}
where \(\mathfrak P_T=V_{\mathrm{obs}}/2+V_{\mathrm{replay}}/4\),
\(V_{\mathrm{obs}}=\sum_t 1/p_t\) and
\(V_{\mathrm{replay}}=q_*^{-1}\sum_i a_i\binom{\delta_i}{2}\).
If \(\alpha\le a_t(1+d_t+\sigma_t)\le1\) for fixed \(\alpha>0\), then
\(V_{\mathrm{obs}}\le \mathrm e(T+D+\eff)/\alpha\) and \(V_{\mathrm{replay}}\le\mathrm e\eff/2\).
\end{theorem}
The first bound pays for changes in past feedback; the second pays once if this round is blocked. The proof can combine them: pay once if any of the oldest blockers proposes and replay the rest. Only the analysis chooses how many (Appendix~\ref{app:cutoff}, with a strict improvement in Appendix~\ref{app:split}). Calibration is sufficient, not necessary. For the harmonic cutoff and total count, \(Y_t\) alone gives no positive uniform factor. Both early comparisons give a best uniform factor of \(1/2\), even given the unordered delay list. Seeing \(Y_t,Q_t\) gives \(1\), with the same regret order on \(D\le T\). The factor \(1/2\) limits these comparisons, not all two-bit messages (\hyperref[par:pair-factor]{p.~\pageref*{par:pair-factor}}).

Appendix~\ref{sec:diagnostic} implements \eqref{eq:admit}--\eqref{eq:predict} in four steps. A heap records open intervals; \(M\) is the last end time of a positive proposal. Only an actual request uses the slot. The algorithm uses \(O(T\log(T+1)+KT)\) real operations and \(O(T+K)\) words, not constant total memory.

\section{Analysis of the one-slot learner}

\begin{theorem}[Announced delays]\label{thm:upper}
Given \(T\), the one-slot rule in Section~\ref{sec:sampler} satisfies, for every fixed \(\eta>0\),
\begin{equation}\label{eq:upper}
 \E R_T\le (\ln K)/\eta+\eta V(\eff),\qquad V(B)=\mathrm eT/2+9\mathrm eB/8 .
\end{equation}
\end{theorem}

\begin{theorem}[Announced budget class]\label{thm:minimax}
For \(0\le B\le T(T-1)/2\) and any \(C\ge1\), \(M_C(T,K,B)\) lies between
\(\tfrac1{16}\min\{T,\sqrt{(T+B)\ln K}\}\) and \(\min\{T,2\sqrt{V(B)\ln K}\}\).
The lower bound allows unlimited slots and advance knowledge of all delays (Appendix~\ref{app:budget}).
\end{theorem}

\subsection{Interval geometry controls the sampling cost}

\begin{lemma}[Single-slot sampler]\label{lem:schedule}
(i) Actual requests are disjoint on every realization.
(ii) Their unconditional propensities satisfy \(\PP(U_t=1)=p_t>0\),
\(1/p_t\le\mathrm e(1+\delta_t+\sigma_t)\), and \(\sum_{t=1}^T 1/p_t\le \mathrm e(T+2\eff)\).
\end{lemma}
\begin{proof}
If \(i<t\) is admitted and its request still occupies the slot at \(t\), then \(i\in A_t\) and \(Z_i=1\). Equation~\eqref{eq:admit} forbids \(U_t=1\). Clipping preserves all overlaps inside the horizon, and there are no new starts after it. The formula for \(p_t\) follows by independence.

Fix \(m=|A_t|\). All \(m+1\) intervals indexed by \(A_t\cup\{t\}\) cover \(t\). For each \(i\in A_t\), predecessors in this collection also cover \(i\), so count toward \(\sigma_i\); successors have distinct starting times in \((i,e_i]\), so there are at most \(\delta_i\) of them. Thus \(m\le\sigma_i+\delta_i\) and \(a_i\le 1/(1+m)\). If \(m>0\),
\[
 q_t\ge (1-1/(m+1))^m=(1+1/m)^{-m}\ge\mathrm e^{-1};
\]
for \(m=0\) the bound also holds. Hence \(1/p_t\le\mathrm e(1+\delta_t+\sigma_t)\). Each interval contributes exactly \(\delta_i\) times to the later counts \(\sigma_t\); summing proves the result.
\end{proof}

\subsection{Hedge on the admitted rounds}\label{sec:hedge-on-admission}

Consider the virtual predictor \(y_t=\HH(\sum_{s<t}g_s)\). Unlike \(x_t\), it may use unavailable loss vectors; we never implement it. Whenever \(U_t=1\), all earlier accepted requests have returned, so \(x_t=y_t\). If \(U_t=0\), \(g_t=0\). Thus replacing \(y_t\) by \(x_t\) in inner products against \(g_t\) or its coordinatewise square \(g_t^2\) changes nothing, pathwise.

Write \(m_t=-\eta^{-1}\ln\sum_j y_t(j)\exp(-\eta g_t(j))\) for the one-round change in the Hedge potential. These changes telescope, so \(\sum_t m_t\le\sum_t g_t(j)+(\ln K)/\eta\) for each expert \(j\). Since the losses are nonnegative, \(m_t\ge0\). The inequalities \(\exp(-z)\le1-z+z^2/2\) for \(z\ge0\) and \(\ln u\le u-1\) give
\[
 \E[\ip{y_t}{g_t}-m_t]\le(\eta/2)\E\ip{y_t}{g_t^2}\le\eta/(2p_t).
\]
Here \(\ip{y_t}{g_t^2}\le U_t/p_t^2\). For the announced rule, Lemma~\ref{lem:schedule} gives
\begin{equation}\label{eq:weighted}
 \E\sum_t(\ip{x_t}{g_t}-g_t(j))
 \le \frac{\ln K}{\eta}+\frac{\eta\mathrm e}{2}(T+2\eff).
\end{equation}
Each expert's estimate is unbiased, but the predictor's loss need not be. There are two ways to handle it.

\paragraph{Pay once for a blocked round.}\label{sec:blocked-charge}
Let \(B_t\) be the event that no earlier positive proposal still covers \(t\), and let \(f_t=\ip{x_t}{\ell_t}\). On a fixed input, \(x_t\) and \(B_t\) depend only on past proposals. The fresh proposal has mean \(a_t\), and \(y_t=x_t\) on admission. Since \(p_t=a_t q_t\), this gives
\(q_t\E\ip{y_t}{g_t}=\E[f_t\mathbf1_{B_t}]\).
On \(B_t^c\) we pay at most one in actual loss. Using \(m_t\ge0\) and the last quadratic inequality,
\[
 \E[f_t-m_t]\le 1-q_t+q_t\E[\ip{y_t}{g_t}-m_t]
                \le 1-q_t+\eta/(2a_t).
\]
Telescoping gives the second bound in \eqref{eq:proposal-cost}. For a subset \(J\), pay one only if a proposal in \(J\) is still blocking. Otherwise compare the prediction with just these coins erased to the one with all of \(A_t\) erased. Only delivered updates can change; the next argument bounds their effect. Appendix~\ref{app:cutoff} combines the two charges without conditioning the mix loss.

\subsection{Stability under conditional replay}\label{sec:coupling}

Conditioning on a request changes which losses the learner has already seen.
We first bound the effect on the prediction, then count the changes for our sampler.

\begin{theorem}[Stability--replay]\label{lem:bias}
On a fixed input let \(p_t=\PP(U_t=1)>0\), \(p_{st}=\PP(U_s=U_t=1)\),
\(g_t=U_t\ell_t/p_t\) and \(x_t=\Phi_t(\sum_{s\in O_t}g_s)\).
Here \(O_t\) is a fixed set of past indices due before prediction \(t\);
the fixed maps to the simplex satisfy
\(|\ip{\Phi_t(v+h)-\Phi_t(v)}{\ell}|\le\beta_t\|h\|_\infty\)
for \(v,h\ge0,\ \ell\in[0,1]^K\).
Pair two copies of \((U_s:s\in O_t)\), one ordinary and one given \(U_t=1\).
Suppose they can be paired so that at each coordinate the difference has
a fixed sign (possibly different signs at different coordinates). Then
\begin{equation}\label{eq:conditional}
 \Delta_t:=\left|\E\ip{x_t}{g_t}-\E\ip{x_t}{\ell_t}\right|
 \le\beta_t\sum_{s\in O_t}\left|p_{st}/(p_sp_t)-1\right|.
\end{equation}
For \eqref{eq:admit} with independent proposals, integer lengths \(b_i\ge0\),
\(A_t=\{i<t:i+b_i\ge t\}\), \(O_t\cap A_t=\varnothing\) and
\(a_i=(1+b_i+|A_i|)^{-1}\), this gives, for nonincreasing \(\beta_t\),
\[
 \sum_t\Delta_t\le\mathrm e\sum_i\beta_i a_i\binom{k_i}{2}
 \le(\mathrm e/2)\sum_i\beta_i k_i,\qquad k_i=\min(b_i,T-i).
\]
\end{theorem}
\begin{proof}
Write \(U'_s\) for the conditional copy. Weighting today's loss by \(U_t/p_t\)
gives the mean prediction loss given \(U_t=1\). Both copies use the
original denominators \(p_s\). Start with the updates present in both.
Adding the others to reach each copy and applying stability twice bounds
the loss difference by \(\beta_t\sum_{s\in O_t}|U'_s-U_s|/p_s\).
By the fixed sign, \(\E|U'_s-U_s|=|\E U'_s-\E U_s|
=|p_{st}/p_t-p_s|\). This proves \eqref{eq:conditional}.

For our sampler, draw the ordinary coins, clear those in \(A_t\), and
recompute past admissions. This is their joint law given admission:
today's coin is one, the cleared coins are zero, and all other coins
keep their law. For \(s\in O_t\) the coin proposing \(s\) is unchanged;
only blockers can disappear, so \(U'_s\ge U_s\). Put
\(Q_{s,t}=\prod_{i\in A_s\cap A_t}(1-a_i)\). Independence and the
clique bound \(Q_{s,t}\ge q_t\ge1/\mathrm e\) give
\begin{equation}\label{eq:delete}
 p_{st}/(p_s p_t)-1=(1-Q_{s,t})/Q_{s,t}
                 \le\mathrm e\sum_{i\in A_s\cap A_t}a_i .
\end{equation}
Indeed \(i\) can be a shared blocker only for \(i<s<t\le i+k_i\):
at most \(\binom{k_i}{2}\) pairs. Use \(\beta_t\le\beta_i\) and
\(a_i\le1/(1+k_i)\) and sum.
\end{proof}

The pairing is a condition on the whole delivered history, not on each
pair of requests separately. Appendix~\ref{sec:diagnostic} verifies it
for a coin tossed only when free and shows why pair probabilities alone can fail.
To obtain regret one still needs usable weights and a potential bound.

\paragraph{Examples.}
Along the segment \(v+uh\), the derivative of the Hedge loss is minus
\(\eta_t\) times the covariance of \(\ell(J)\) and \(h(J)\) under the current
weights. Each standard deviation is at most half its range; integration
gives \(\beta_t=\eta_t/4\). At constant \(\eta\) the bias is thus at
most \(\mathrm e\eta\eff/8\). The stability condition is not specific to
Hedge: Euclidean projection with step \(\alpha_t\) gives
\(\beta_t=K\alpha_t/4\) (Appendix~\ref{sec:diagnostic}).

To prove Theorem~\ref{thm:upper}, take the best expert for the fixed losses in \eqref{eq:weighted}. Theorem~\ref{lem:bias} adds at most \(\eta\mathrm{e}\eff/8\) to correct the predictor loss. The comparator needs no correction. This gives \eqref{eq:upper}; optimize at \(B\) and use \(R_T\le T\).

\section{Competing with hindsight without knowing the horizon}\label{sec:anytime}

If the first \(\lfloor\sqrt T\rfloor\) vectors are due at \(T\) and the
rest arrive immediately, excluding the first group improves the bound
from order \(T^{3/4}\) to \(\sqrt T\) at fixed \(K\) \citep[Ex.~8, Thm.~6]{thune2019}.
Waiting times already give a best-subset bound \citep[Thm.~2]{zimmert2020}.
In fact the skipping rule of \citet[Alg.~4, Thm.~G.1]{ryabchenko2026reduction}
can flag a near-best set for two experts from our notices alone, even if
we never request a vector (Appendix~\ref{app:variable}). The task here is
to learn on \emph{all} rounds when a flag cannot free the slot.

\paragraph{Count waiting time already spent.}
Use the same public count in both protocols. The step size for prediction is
\begin{equation}\label{eq:clock}
 \eta_t=\sqrt{\Lambda/V_{t-1}},\qquad
 c_t=\lfloor1/(2\eta_t)\rfloor,\qquad V_t-V_{t-1}=1+n_t .
\end{equation}
A notice at the end of \(t\) first affects prediction \(t+1\). Call \(i\)
short if \(d_i\le c_i\). With two experts and delays \((2,0,0)\), the
first cap is one: interval 1 counts at prediction 2 but not 3, although
a request would occupy the slot at both.

After predicting, use one of two rules. For a chosen query draw
\(b_t\in\{-1,0,\ldots,c_t\}\) with \(\PP(b_t\ge k)=1/(1+n_t+k)\)
for \(0\le k\le c_t\); propose on a yes to \(d_t\le b_t\).
For a service cutoff, propose if both \(d_t\le Q_t\) and \(n_t\le Q_t\)
and a fresh fair coin lands heads. Always draw proposals, even when busy. Request exactly
when this round proposes and no earlier positive proposal is still open.
Keep only delivered short losses. At prediction \(t\), divide each such
loss from \(s\) by \(a_s\) times the product of \(1-a_i\) over expired
short \(i<s\) that were still open at \(s\), then apply Hedge at rate
\(\eta_t\). A notice gives \(d_i\); the stored \(n_i,c_i\) give the rest.

\begin{proof}[Proof of Theorem~\ref{thm:anytime}]
\emph{Why short rounds can be used in the proof.} On a fixed input the
caps depend on notices, not on requests. Fix the proposal coins outside
the short set \(G=\{i:d_i\le c_i\}\). The short coins are still independent.
Fixing which long requests went through can change their law.
Run the short coins alone. If a positive long proposal covers a short
start, give that start zero loss but keep its coin: it can still block a
later request. The two runs feed Hedge the same sum at each prediction.
Any extra update is zero; the others have the same notice weights. The
learner never has to classify an unexpired index as short.

Put \(z_i=\min(d_i,c_i)\) and \(P=\sum_i\eta_i(1+z_i)\).
In the short process, conditioning on admission today clears today's blockers.
For a short \(s\) due before today, let \(p_s\) be its original admission
probability and \(r\) the probability that no shared blocker proposes.
Clearing the shared blockers raises the chance of admitting \(s\) to
\(p_s/r\), but replay keeps the denominator \(p_s\). The learner's
notice denominator is \(p_s/r\) on the original draws. Thus the expected
coefficients of the same masked loss are \(1/r\) and \(r\), respectively:
we pay for their difference only once (Appendix~\ref{app:variable}).
Here \(r\ge1/\mathrm e\) by the interval argument of Lemma~\ref{lem:schedule}.
A short blocker \(i\) can occur in at most \(\binom{\delta_i}{2}\) such pairs;
its charge is \(O(\eta_i a_i\delta_i^2)=O(\eta_i z_i)\).
The Hedge potential costs \((\ln K)/\eta_T+O(P)\) on the same short rounds.
Restoring losses costs at most one per long start and per short start
covered by a positive long proposal. Each long \(i\) pays
\(\eta_i(1+c_i)>1/2\) in \(P\). It proposes with probability at most
\(1/[2(1+d_i)]\) (zero for the chosen query) and then covers at most
\(d_i\) starts. The expected cost of restoring losses is thus \(O(P)\).

\emph{What the clock pays for.} Write \(X=\sqrt{\Lambda V_T}\). An age is
charged at its start rate \(\eta_i\), but counted later at a smaller rate.
Monotone caps and distinct ages give \(n_t\le c_t\).
Thus \(\sqrt{V_t}-\sqrt{V_{t-1}}\le(1+c_t)/(2\sqrt{V_{t-1}})
\le1/(2\sqrt\Lambda)\). During the first \(c_i\) steps after \(i\),
\(\eta_i/\eta_t=\sqrt{V_{t-1}/V_{i-1}}\le1+1/(4\Lambda)\le5/4\).
Each of the first \(\min(z_i,T-i)\) wait steps is counted in some \(n_t\).
Only the final \(c_T\) starts can run past \(T\) before using up their charge;
each contributes at most \(\eta_i c_i\le1/2\) beyond \(T\).
Consequently \(P\le(5/4)\sum_t\eta_t(1+n_t)+c_T/2\).
Since \(1+n_t\le V_{t-1}/2\), factoring each increment as a difference
of squares gives \(\sum_t\eta_t(1+n_t)\le(1+\sqrt{3/2})X\).
Both \(c_T\) and \((\ln K)/\eta_T\) are at most \(X\).

\emph{One comparison for every set.} The caps determine \(G\); the
reference set \(S\subseteq[T]\) is arbitrary. Counting the same ages by start time gives
\begin{equation}\label{eq:hindsight-clock}
 V_T=4\Lambda+T+\sum_{i\le T}\min\{d_i,c_i,T-i\}
 \ \le\ 4\Lambda+T+D_{\bar S}+|S|c_T .
\end{equation}
These charges stop at \(T\); real requests do not. As \(\Lambda c_T\le X/2\),
we get \(X^2\le4\Lambda^2+\Lambda(T+D_{\bar S})+|S|X/2\).
Solving gives \(X\le |S|/2+\sqrt{4\Lambda^2+\Lambda(T+D_{\bar S})}\).
For \(\Lambda\le T\) this gives the claimed rate; otherwise use \(R_T\le T\).

The notices give a set that only grows: flag \(i\) the first time it is
still open past its stored cap. At \(T\) the set is
\(S_c=\{i\le T:\delta_i>c_i\}\). Each flagged start pays
\(\eta_i(1+c_i)>1/2\) in \(P\), so \(|S_c|\le2P=O(X)\).
Outside \(S_c\) the clock counts every wait, so
\(\sqrt{\Lambda(T+D_{\bar S_c})}\le X\). For \(\Lambda\le T\), this
set's cost is therefore within a constant factor of the best hindsight
cost by \eqref{eq:hindsight-clock}. The notices also give an exact
minimizer at each endpoint, but staying exact can require removing a flag
(Appendix~\ref{app:variable}). Neither set changes any request.
\end{proof}

\section{What if the current delay is not announced?}\label{sec:hidden}

Start with expiry notices only. Such notices are available even for unrequested indices, but their loss vectors are never revealed. Public notices also appear in \citet[Fig.~1]{ryabchenko2026}. Here tracking remains nonpreemptive: learning that today's request did not expire immediately does not let the learner undo it.

\begin{theorem}[One hidden long delay]\label{thm:hidden}
Let \(K=2,\ C=1,\ T\ge4\), and \(m=\lfloor T/4\rfloor\). Give the learner \(T\) and the unordered multiset of delays: one \(2m\) and \(T-1\) zeros. For every randomized learner in the expiry-only protocol there are fixed losses and an ordering of this multiset with \(D=\eff=2m\) on which \(\E R_T\ge m^{2/3}/16\).
\end{theorem}

\emph{Proof idea.} Put the long delay just after \(m\) immediate rounds with independent fair complementary losses. If the expected number \(n\) of prefix requests is at most \(m^{2/3}\), tilting the fair bits by order \(m^{-1/3}\) changes the observable transcript too little to identify the better expert. Otherwise hide the long delay at a uniform prefix position. Histories agree through commitment there, so the hit probability is \(n/m\). A hit conceals the better expert on the next \(m\) rounds, at expected cost \(m/2\); the prefix excess is zero \emph{without} conditioning on a hit. Appendix~\ref{app:trap} gives both experiments and constants.

Testing by query counts goes back to \citet[Thm.~30]{audibert2010}; see also \citet[Thm.~35]{ryabchenko2025}. Here a request costs \emph{future} observations. Two slots defeat this witness: request every round and learn from the immediate vectors, omitting at most one loss. This argument fails when even short requests can overlap.

\begin{corollary}[Which information is timely?]\label{cor:commit}
Fix \(K=2,\ C=1\), public \(T\), and \(D\le T\). In the post-decision-report family, the minimax expected regret is \(\Theta(\sqrt T)\) for a learner-chosen threshold and \(\Theta_f(T^{2/3})\) for each \emph{horizon-independent deterministic finite code} \(f\), including a constant code. The lower-bound constant and onset may depend on \(f\). As separate baselines, full disclosure before commitment gives the fast rate; expiry-only gives the slow rate. No upper bound requires multiset advice.
\end{corollary}
\begin{proof}
Take \(S=\varnothing\) in Theorem~\ref{thm:anytime}; the zero-delay lower bound of Theorem~\ref{thm:minimax} holds even with the entire schedule known. Giving the exact duration before commitment can simulate a threshold reply.

\emph{Why a fixed code fails.} Every codeword has a least duration; let \(r_f\) be the largest of these representatives. Take \(m=\lfloor T/\max\{4,r_f+2\}\rfloor\). For large \(T\), some \(s\le r_f<2m\) has \(f(s)=f(2m)\). The public list has \(m\) short delays \(s\) and one long delay \(2m\) among the first \(m+1\) rounds, then zeros. Thus \(D=m(s+2)\le T\).

In the fair reference the long delay is at \(m+1\); write \(n=\sum_{j\le m}\PP_0(U_j=1)\). Testing a tilt costs information only for prefix vectors \emph{delivered} by \(m\), at most \(n\) in expectation (Appendix~\ref{app:trap}). To test for a trap, move the long delay to a uniform \(J\in[m]\). Given \(J=j\), earlier short requests occupy the same \([i,i+s]\) and deliver the same losses. If busy at \(j\) both runs decline; if free they see the same codeword. Thus \(\PP(\mathrm{hit})=n/m\), counting \emph{requests}, not deliveries. A hit hides the independent good expert on rounds \(m+1,\ldots,2m\). Prefix excess is zero unconditionally, not necessarily on a hit. This gives \(\Omega_f(T^{2/3})\).

\emph{One scheduler also attains the slow rate.} Ignore the code and propose with constant probability \(a\). Since \(1-q_t\le a\sigma_t\) and \(\sum_t\sigma_t=\eff\), the second bound in \eqref{eq:proposal-cost} gives
\[
 \E R_T\le (\ln K)/\eta+\eta T/(2a)+a\eff .
\]
Take \(a=T^{-1/3}/2\), \(\eta=T^{-2/3}\). Even in expiry-only, the previous end-of-round notices tell us which indices remain unexpired, including declines. Their count gives \(p_t=a(1-a)^{\sigma_t}\), and their proposal flags determine whether a previous proposal blocks \(t\). No future expiry is needed.

The slow rate and the busy-slot charge are due to \citet[Alg.~2, Thm.~32]{ryabchenko2025}, who need no notices on declines and weight by the inverse coin probability. The fixed-code lower bound is not uniform over horizon-dependent codes: \(O(\log T)\) symbols suffice for the fast rate (Appendix~\ref{app:growing}).
\end{proof}

\subsection{Why a public delay list is not enough}\label{sec:list-sketch}
With exact reports, a learner can simulate either late bit: decide using \(Y_t\), then draw \(Q_t\) given \(Y_t,d_t\) and test the known count (Appendix~\ref{app:cutoff}). A late bit can also be ignored. Without reports the lower bound, not necessarily the simulation, survives.

Round delays \(m,\ldots,1\) up to powers of two. The intervals overlap, so their request probabilities sum to at most one. Mark a position in proportion to its regular yes probability; replace its delay by \(M=m^2\). Earlier positions stay regular. Forcing a yes at the mark gives request probability at most \(1/\harm\) on average: weight each position's response on its own past by its yes probability and divide by their sum \(\harm\).

Publish three equally likely tests: a trap, marks tilted toward one expert, and a fair control. Reserve \(N=\lfloor T/(16M)\rfloor\) regular blocks, \(N\) entries of length \(M\), and a trap of length \(T/4<A\le T/2\). Put unused entries in the tail; the common list costs \(D\le2NM+A\le5T/8\). For the proof, run the tilted schedule with fair losses. Let \(n\) be its expected number of requested marks, and \(q\) the trap test's hit probability. At the same weighted position in a uniform block the fair reference and trap have the same past law. Their replies differ only if \(M\le Q_t<A\): the mark says yes, the trap no. Thus \(n/N-q\le a=1/[(1+M)\harm]\) by the forced-yes bound, even for a policy that prefers a no.

Set \(\epsilon=1/(4\sqrt{1+2Na})\) before play. If \(q>a\), the trap costs at least \(Aq/2\) in expectation; prefix excess averages to zero without conditioning on a hit. Otherwise \(n\le2Na\). Choose a block uniformly from \emph{all} blocks and stop at its mark's prediction. Only previously delivered marked losses contribute to KL, at most \(n\epsilon^2\le1/16\) by \eqref{eq:marked-prediction-kl}. Pinsker gives expected excess at least \(\epsilon N/4\) in the tilted test. The fair control costs order \(\sqrt T\) even with early bits. Appendix~\ref{app:private} chooses \(m\) for a mixture cost \(\Omega(\sqrt{T\harm})\), with \(\harm=\Theta(1+s)\) for large \(T\) and \(s\ge6\). Averaging selects a fixed input, not fixed learner or service coins.

Not every list is hard: distinct powers of two give load \(\sum_{i\in A_t}1/(1+d_i)<2\) (Appendix~\ref{app:private}). Restarts without \(T\) preserve pending requests (Appendix~\ref{app:notices}).

\paragraph{How much can one upper bound explain?}
For the six protocols with exact reports in Table~\ref{tab:signals}, fix two experts, one slot, known \(T\) and no list advice. Define
\begin{equation}\label{eq:signal-cost}
 \Gamma_T(\mathsf S)=\inf_{\pi}\ \sup_{d:\,\sum d_t\le T}
          \mathfrak P_T(a^\pi(d),d).
\end{equation}
For each protocol, one loss-independent rule \(\pi\) from Theorem~\ref{lem:calibration} must handle every schedule. The quadratic bound \(2\sqrt{\Gamma_T\ln 2}\) is sharp in five rows: \(\Gamma_T=\Theta(T)\) for a chosen query, a revealed cutoff or two early bits, and \(\Theta(T\ln(2T))\) with the second bit late or absent.

For a fixed finite code a long round can look short. Replay counts each pair it covers and gives \(T^{3/4}\); paying once per blocked round gives the sharp \(T^{2/3}\). With unit delays the comparison reverses. A proposal at \(i\) blocks \(i+1\), so the two charges sum to \(a_i+\eta/(2a_i)\ge\sqrt{2\eta}\). Paying per blocked round cannot beat \(T^{2/3}\); replay counts no pairs and gives \(O(\sqrt T)\). In every row one rule and step size chosen in advance attain the minimax order via \eqref{eq:proposal-cost}, not necessarily the best bound on each schedule (\hyperref[par:two-costs]{p.~\pageref*{par:two-costs}}).

\section{Comparison and scope}\label{sec:related}

\paragraph{Which capacity constraint?} The logarithmic slot count in Table~6 of \citet{ryabchenko2025} is a sufficient condition, not a lower bound. Their Table~8 bounds capacity in expectation.

\begin{table}[ht]\centering
\caption{No cancellation in the rows shown. Rates displayed for \(K=2,\ D\le T\). Only the last row also compares with arbitrary hindsight sets.}\label{tab:prior}
\begin{tabular}{@{}llll@{}}
\hline
Result & Before commitment & Capacity & Guarantee\\ \hline
Thm.~10 / Table~6 & Exact duration & Hard \(C=\Omega(\ln T)\) & \(O(\sqrt T)\)\\
App.~H, Thm.~32 & No duration & Hard \(C=1\) & \(O(T^{2/3})\)\\
App.~I, Table~8 & Exact duration & In mean, \(C_E=1\) & \(O(\sqrt{T\ln T})\)\\
Our Thm.~\ref{thm:anytime} & Query or two early bits & Hard \(C=1\) & \(O(\sqrt T)\)\\ \hline
\end{tabular}\end{table}
\noindent In the announced full-vector game of \citet[Fig.~1]{ryabchenko2025}, each \(d_t\) answers the query and gives the expiry even on a decline. Sampling an action from \(x_t\) independently of the request preserves the mean loss \(\ip{x_t}{\ell_t}\) and the comparator. Theorem~\ref{thm:anytime} with \(S=\varnothing\) gives \(O(\sqrt{(T+\eff)\ln K})\) without knowing \(T\). This answers their small-capacity question (Section~6) for announced round delays and full vectors, not bandit feedback or general convex losses. Without reports we need expiry notices on declines.
\paragraph{When does information arrive?} A feedback graph can inform the action \citep[\href{https://arxiv.org/abs/1502.07617v1}{full version, Thm.~9}]{alon2015}; a surrogate can guide which labels to buy under a query budget \citep{cesabianchi2005,audibert2010,lee2026surrogate}. Here the prediction is already fixed. The message changes whether to commit the slot, not which expert to follow today. Intermediate observations in delayed bandits need no request \citep{esposito2023}. \citet[Cor.~1]{wang2026} also decide which feedback to track, but bound a conformal risk gap, not regret to the best expert.

\paragraph{What did the learner see before predicting?} Feasible request probabilities \citep{feldman2016} do not specify which losses a predictor has seen. \citet[Def.~5, Thm.~7]{ryabchenko2025} use the same observation probability on every free-slot history at round \(t\). With \(d=(1,1,0)\), their Scheduler~3 can match our three marginal request probabilities using coins of means \(1/2,1/3,2/5\) when free. Yet given a request on round 3, the chance of having seen the first vector is \(3/5\) under their rule and \(1/2\) under ours. Theorem~\ref{lem:bias} bounds the effect of such changes on prediction loss.

Inverse-duration sampling and busy-round charges appear in \citet[Lemmas~8--9, Thm.~32]{ryabchenko2025}. \citet[Fig.~1, Cor.~G.1]{ryabchenko2026} also treat nonpreemptive announced delays and notices on declines; their Thm.~5.1 and \citet[Thm.~6]{xiang2026} use \(C\ge1+\ln T\). Appendices~\ref{app:partial} and~\ref{app:tails} vary cutoff sharing and the cutoff distribution.

\bibliographystyle{plainnat}
\renewcommand{\bibsection}{\section*{\refname}\addcontentsline{toc}{section}{\refname}}
\begingroup\raggedright\bibliography{references}\endgroup

@article{chen2013,
  author = {Chen, Louis H. Y. and R{\"o}llin, Adrian},
  title = {Approximating Dependent Rare Events},
  journal = {Bernoulli}, volume = {19}, number = {4}, pages = {1243--1267},
  year = {2013}, doi = {10.3150/12-BEJSP18}
}

@article{weinberger2002,
  author = {Weinberger, M. J. and Ordentlich, E.},
  title = {On Delayed Prediction of Individual Sequences},
  journal = {IEEE Transactions on Information Theory},
  volume = {48}, number = {7}, pages = {1959--1976}, year = {2002},
  doi = {10.1109/TIT.2002.1013136}
}

@inproceedings{bertschinger2014,
  author = {Bertschinger, Nils and Rauh, Johannes},
  title = {The {Blackwell} Relation Defines No Lattice},
  booktitle = {2014 IEEE International Symposium on Information Theory},
  pages = {2479--2483}, year = {2014}, publisher = {IEEE},
  note = {Section and lemma numbering: arXiv:1401.3146v1},
  url = {https://arxiv.org/abs/1401.3146v1},
  doi = {10.1109/ISIT.2014.6875280}
}

@article{cesabianchi2005,
  author = {Cesa-Bianchi, Nicol{\`o} and Lugosi, G{\'a}bor and Stoltz, Gilles},
  title = {Minimizing Regret with Label Efficient Prediction},
  journal = {IEEE Transactions on Information Theory},
  volume = {51}, number = {6}, pages = {2152--2162}, year = {2005},
  doi = {10.1109/TIT.2005.847729}
}

@inproceedings{joulani2016,
  author = {Joulani, Pooria and Gy{\"o}rgy, Andr{\'a}s and Szepesv{\'a}ri, Csaba},
  title = {Delay-Tolerant Online Convex Optimization: Unified Analysis and Adaptive-Gradient Algorithms},
  booktitle = {Proceedings of the Thirtieth AAAI Conference on Artificial Intelligence},
  year = {2016}, doi = {10.1609/aaai.v30i1.10320}
}

@inproceedings{zimmert2020,
  author = {Zimmert, Julian and Seldin, Yevgeny},
  title = {An Optimal Algorithm for Adversarial Bandits with Arbitrary Delays},
  booktitle = {Proceedings of the Twenty Third International Conference on Artificial Intelligence and Statistics},
  series = {Proceedings of Machine Learning Research},
  volume = {108}, pages = {3285--3294}, year = {2020}, publisher = {PMLR},
  url = {https://proceedings.mlr.press/v108/zimmert20a.html}
}

@inproceedings{masoudian2024,
  author = {Masoudian, Saeed and Zimmert, Julian and Seldin, Yevgeny},
  title = {A Best-of-Both-Worlds Algorithm for Bandits with Delayed Feedback with Robustness to Excessive Delays},
  booktitle = {Advances in Neural Information Processing Systems},
  volume = {37}, pages = {141071--141102}, year = {2024},
  url = {https://arxiv.org/abs/2308.10675}
}

@article{bistritz2022,
  author = {Bistritz, Ilai and Zhou, Zhengyuan and Chen, Xi and Bambos, Nicholas and Blanchet, Jose},
  title = {No Weighted-Regret Learning in Adversarial Bandits with Delays},
  journal = {Journal of Machine Learning Research}, year = {2022},
  volume = {23}, number = {139}, pages = {1--43},
  url = {https://jmlr.org/papers/v23/20-411.html}
}

@inproceedings{thune2019,
  author = {Thune, Tobias Sommer and Cesa-Bianchi, Nicol{\`o} and Seldin, Yevgeny},
  title = {Nonstochastic Multiarmed Bandits with Unrestricted Delays},
  booktitle = {Advances in Neural Information Processing Systems},
  volume = {32}, year = {2019},
  url = {https://proceedings.neurips.cc/paper_files/paper/2019/hash/0e4f5cc9f4f3f7f1651a6b9f9214e5b1-Abstract.html}
}

@inproceedings{ryabchenko2025,
  author = {Ryabchenko, Alexander and Attias, Idan and Roy, Daniel M.},
  title = {Capacity-Constrained Online Learning with Delays: Scheduling Frameworks and Regret Trade-offs},
  booktitle = {Proceedings of Thirty Eighth Conference on Learning Theory},
  editor = {Haghtalab, Nika and Moitra, Ankur},
  series = {Proceedings of Machine Learning Research},
  volume = {291},
  pages = {4973--5014},
  year = {2025},
  publisher = {PMLR},
  url = {https://proceedings.mlr.press/v291/ryabchenko25a.html}
}

@misc{ryabchenko2026,
  author = {Ryabchenko, Alexander and Attias, Idan and Roy, Daniel M.},
  title = {Capacity-Constrained Online Convex Optimization with Delayed Feedback},
  year = {2026},
  howpublished = {{NeurIPS} 2026, poster},
  note = {Theorem numbering: arXiv:2606.11711v2},
  url = {https://neurips.cc/virtual/2026/poster/151561}
}

@misc{ryabchenko2026reduction,
  author = {Ryabchenko, Alexander and Attias, Idan and Roy, Daniel M.},
  title = {A Reduction from Delayed to Immediate Feedback for Online Convex Optimization with Improved Guarantees},
  year = {2026},
  howpublished = {{NeurIPS} 2026, poster},
  note = {Theorem numbering: arXiv:2602.02634v2},
  url = {https://neurips.cc/virtual/2026/poster/155853}
}

@misc{xiang2026,
  author = {Xiang, Anling and Yang, Yuwen and Shen, Yang},
  title = {Beyond Peak Backlog: Conditional Energy and Temporal Geometry in Capacity-Constrained Delayed Bandit Optimization},
  year = {2026},
  howpublished = {arXiv preprint arXiv:2608.16216v1},
  url = {https://arxiv.org/abs/2608.16216v1}
}

@misc{wang2026,
  author = {Wang, Bowen and Simeone, Osvaldo},
  title = {Capacity-Constrained Delayed Feedback for Online Conformal Risk Control},
  year = {2026},
  howpublished = {arXiv preprint arXiv:2611.17059v1},
  url = {https://arxiv.org/abs/2611.17059v1}
}

@inproceedings{feldman2016,
  author = {Feldman, Moran and Svensson, Ola and Zenklusen, Rico},
  title = {Online Contention Resolution Schemes},
  booktitle = {Proceedings of the Twenty-Seventh Annual ACM-SIAM Symposium on Discrete Algorithms},
  year = {2016},
  pages = {1014--1033},
  publisher = {Society for Industrial and Applied Mathematics},
  doi = {10.1137/1.9781611974331.ch72},
  url = {https://doi.org/10.1137/1.9781611974331.ch72}
}

@article{audibert2010,
  author = {Audibert, Jean-Yves and Bubeck, S\'{e}bastien},
  title = {Regret Bounds and Minimax Policies under Partial Monitoring},
  journal = {Journal of Machine Learning Research},
  volume = {11},
  number = {94},
  pages = {2785--2836},
  year = {2010},
  url = {https://jmlr.org/papers/v11/audibert10a.html}
}

@inproceedings{alon2015,
  author = {Alon, Noga and Cesa-Bianchi, Nicol{\`o} and Dekel, Ofer and Koren, Tomer},
  title = {Online Learning with Feedback Graphs: Beyond Bandits},
  booktitle = {Proceedings of the 28th Conference on Learning Theory},
  series = {Proceedings of Machine Learning Research},
  volume = {40}, pages = {23--35}, year = {2015}, publisher = {PMLR},
  url = {https://proceedings.mlr.press/v40/Alon15.html}
}

@inproceedings{esposito2023,
  author = {Esposito, Emmanuel and Masoudian, Saeed and Qiu, Hao and
            van der Hoeven, Dirk and Cesa-Bianchi, Nicol{\`o} and Seldin, Yevgeny},
  title = {Delayed Bandits: When Do Intermediate Observations Help?},
  booktitle = {Proceedings of the 40th International Conference on Machine Learning},
  series = {Proceedings of Machine Learning Research},
  volume = {202}, pages = {9374--9395}, year = {2023}, publisher = {PMLR},
  url = {https://proceedings.mlr.press/v202/esposito23a.html}
}

@misc{lee2026surrogate,
  author = {Lee, Kyungbok and Kosorok, Michael R.},
  title = {The Surrogate Is Not the Reward: Post-Surrogate Primary-Outcome Acquisition in Contextual Bandits},
  year = {2026}, howpublished = {arXiv preprint arXiv:2610.06610v1},
  url = {https://arxiv.org/abs/2610.06610v1}
}
\clearpage
\appendix
\section{Proof of the budget-class converse}\label{app:budget}

Classical delayed-prediction lower bounds repeat the same unknown
outcome until the learner can see it \citep{weinberger2002}; see also
\citet[Theorem~3 and Appendix~D]{ryabchenko2025}. We include the
budget-class construction, including small budgets and large expert
classes. The upper bound in Theorem~\ref{thm:minimax} follows by leaving
all but one slot unused. Set
\[
 h=\lfloor 2B/T\rfloor+1,\quad N=\lfloor T/h\rfloor,\quad M=Nh .
\]
We have \(1\le h\le T\). Use \(N\) blocks of length \(h\). Give each
round in a block delay equal to the number of rounds remaining after
it in that block, so all requests from the block return after its final
prediction. Trailing rounds have zero delay and zero loss. The budget
used is \(Nh(h-1)/2\le T(h-1)/2\le B\).

Let \(m=\min\{N,\lfloor\log_2 K\rfloor\}\). Divide the blocks into \(m\)
groups of sizes \(r_g\) differing by at most one. Use one expert for
each sign pattern \(v\in\{-1,1\}^m\); duplicate experts to fill any
remaining positions. Draw independent uniform signs \(\epsilon_b\)
before play, one per block. In block \(b\) of group \(g\), set the
loss of expert \(v\) to \((1-v_g\epsilon_b)/2\) throughout. Even with
every vector requested and the entire schedule revealed in advance,
every prediction in block \(b\) is independent of its fresh sign.
Hence the expected learner loss is \(M/2\). With free scalar feedback,
playing a pure expert could instead reveal the sign on the first round.

Writing \(S_g=\sum_{b\text{ in }g}\epsilon_b\), the comparator incurs
exactly \(M/2-(h/2)\sum_g|S_g|\). For a sum \(S\) of \(r\) independent
signs, \(\E S^2=r\) and \(\E S^4=3r^2-2r\). H\"older gives
\(\E S^2\le(\E|S|)^{2/3}(\E S^4)^{1/3}\), hence
\(\E|S|\ge\sqrt{r/3}\). Since \(r_g\ge N/(2m)\),
\[
 \E R_T\ge \frac{h\sqrt{Nm}}{2\sqrt6}
 \ge \frac1{\sqrt{48}}\min\{M,\sqrt{Mh\ln K}\},
\]
where \(m\ge\min\{N,\ln K\}/2\). Finally \(M\ge T/2\), \(h\ge1\) and
\(h>2B/T\) imply \(T+B\le 3Th/2\le 3Mh\). The last minimum is at least
\(\min\{T,\sqrt{(T+B)\ln K}\}/2\); the resulting constant
\(1/(2\sqrt{48})\) exceeds \(1/16\). For each randomized learner,
averaging over finitely many sign assignments selects a fixed loss
realization attaining at least this expected regret.

\section{Implementing the sampler and checking selection bias}\label{sec:diagnostic}

\paragraph{A three-round check.}

Use the known-horizon core with \(K=2,T=3\), \(d=(2,0,0)\),
\(\ell_1=(0,0)\), and \(\ell_2=\ell_3=(1,0)\). Round 1 proposes with
probability \(1/3\); if it proposes, neither later round can be
tracked. Otherwise rounds 2 and 3 propose independently with
probability \(1/2\) each. Both have admission probability \(1/3\), yet
\(\PP(U_2=1\mid U_3=1)=1/2\). Put \(b=(1+\exp(3\eta))^{-1}\).
Then \(x_3(1)=b\) if \(U_2=1\), and \(x_3(1)=1/2\) otherwise. Hence
\[
 \E\ip{x_3}{g_3}-\E\ip{x_3}{\ell_3}
   =\left(\tfrac12-\tfrac13\right)(b-\tfrac12)<0 .
\]
There is exactly one possible triple in Theorem~\ref{lem:bias}:
deleting blocker 1 changes whether update 2 is present in prediction 3.

\emph{A predictor other than Hedge.} Take
\(\Phi_t(v)=\Pi_{\Delta_K}(u-\alpha_t v)\) with fixed \(u\) and
\(\alpha_t>0\). Subtracting the midrange of \(h\ge0\) from each coordinate
does not change its effect on the projection. Nonexpansiveness bounds the
predictor change in Euclidean norm by \(\alpha_t\sqrt K\|h\|_\infty/2\).
Its coordinates sum to zero, so centering \(\ell\) at \(1/2\) supplies
another factor \(\sqrt K/2\). This gives the stability claim in
Section~\ref{sec:coupling}, not a regret guarantee by itself.

\paragraph{Why marginals alone do not suffice.}\phantomsection\label{par:common-coin}
Set every delay to zero and every loss to \((0,1)\). Use one fair coin
for all \(T\) proposals: heads requests every vector, tails none.
There are no blockers, and each admission really has probability \(1/2\).
Substitution of these marginals into \(\mathfrak P_T\) gives \(T\).
Yet on tails the Hedge predictor in \eqref{eq:predict} remains uniform
and loses \(T/2\) against expert~1. On heads its regret is nonnegative.
The mean is therefore at least \(T/4\) for every step size, not
\(O(\sqrt T)\). Conditioning on admission now fixes \emph{all} earlier
coins, not just those of current blockers. Theorem~\ref{lem:calibration}
requires independence across rounds on a fixed input.

\paragraph{When conditioning changes some requests up and others down.}
Coupling a vector of indicators to its law given one success is classical
\citep[Thm.~5.1, (5.5)]{chen2013}. In \eqref{eq:conditional} only
delivered coordinates matter, and their signs may differ. Consider a
different one-slot rule: every delay is one, and we toss a fair coin
only when the slot is free, with no shadow blockers. Thus \(U_0=0\) and
\(p_j=(1-p_{j-1})/2\), where \(p_0=0\). A past request at \(s\) has
returned before prediction \(t\) exactly when \(s\le t-2\).

To pair the histories, start the conditional copy at \(U'_t=1\) and
the ordinary copy at \(U_t\sim{\rm Ber}(p_t)\). Run the two-state
request chain backwards. Given a one at \(j\), its predecessor must be
zero; given a zero, the predecessor is one with probability
\(p_{j-1}/(1-p_j)\) by Bayes' rule. The backward transitions are the
same in both copies by the Markov property. Use the same uniform draw
at each step in the two copies, fresh across steps. The transition
reverses weak order, so \(U'_s\ge U_s\) for \(t-s\) even and
\(U'_s\le U_s\) for \(t-s\) odd, simultaneously.

Starting the forward recurrence at \(U_s=1\) rather than at its usual
mean \(p_s\) multiplies the difference by \(-1/2\) at each step. Hence
\[
 \frac{p_{st}}{p_s p_t}-1=(-1/2)^{t-s}\frac{1-p_s}{p_t},\qquad
 \sum_{s\le t-2,\ s\ge1}\left|\frac{p_{st}}{p_sp_t}-1\right|
 \le 3\sum_{k\ge2}2^{-k}=3/2,
\]
since \(1/4\le p_j\le1/2\) for \(j\ge1\). For instance at \(t=4\) the
two ratios minus one are \(-1/5\) and \(3/5\), in time order.
With the marginal weights
\(1/p_s\), Section~\ref{sec:coupling} therefore adds at most
\(3\eta T/8\) in Hedge prediction bias. The potential calculation in
Section~\ref{sec:hedge-on-admission} costs at most \((\ln K)/\eta+2\eta T\) since \(1/p_t\le4\)
and all earlier requests have returned on admission. This gives
\(O(\sqrt{T\ln K})\) with a step size chosen for \(T,K\).
The point is the proof for a different scheduler, not a new unit-delay rate.

\paragraph{Even all two-round probabilities can agree.}
With zero delays draw the three requests uniformly from
\(\{000,011,101,110\}\) before play. As with three independent fair
coins, \(p_s=1/2,\ p_{st}=1/4\) for \(s<t\). Give each round loss
\((0,1)\) and take \(\eta=(\ln2)/2\). After \(n\) requests the second
expert's weight is \(1/(1+2^n)\). Before prediction 3 the usual mean
loss is \((1/2+2/3+1/5)/4=41/120\). Given \(U_3=1\) exactly one
earlier vector arrived, so the mean is \(1/3\): the signed bias is
\(-1/120\), versus zero for independent coins. No fixed-sign pairing
exists: equality of both past marginal means would force equality in
both coordinates almost surely, but the joint past laws differ.
This is a bias on one round, not a regret lower bound.

\paragraph{Single-slot sampler: one round of pseudocode.}
For announced delays, start with an empty heap \(\mathcal H\) and slot, \(M=\lambda=0\), \(L=\mathbf0\).
\begin{tabbing}
\quad\=\quad\=\kill
1.\> Remove heap entries \((e,f)\) with \(e<t\), subtracting their \(f\)'s from \(\lambda\).\\
2.\> Predict \(H_\eta(L)\); read \(d_t\), set \(h=\min(d_t,T-t)\), \(a=(1+h+|\mathcal H|)^{-1}\), \(p=a\exp(\lambda)\).\\
3.\> Draw \(Z\sim\mathrm{Bernoulli}(a)\). If \(Z=1\) and \(M<t\), request and store \((t,t+d_t,p)\).\\
\>\> If \(Z=1\), set \(M\gets\max(M,t+h)\), even if blocked. If \(h>0\), insert\\
\>\> \((t+h,\ln(1-a))\) and add \(\ln(1-a)\) to \(\lambda\), even if \(Z=0\).\\
4.\> If the slot expires at round end, add its vector divided by its stored \(p\) to \(L\); free it.
\end{tabbing}
The heap describes possible blocking intervals, \(M\) records positive proposals, and the slot records an actual request. Only the last consumes capacity. Omitting zero-length heap entries avoids \(\ln 0\).

\section{A private duration bit without a question}\label{app:private}

We first work with exact reports, even on declines. Appendix~\ref{app:notices} gives the upper bound without reports.

\paragraph{Five rounds with known odds.}\label{app:toy-law}
The delay order is \((1,0,0,0,2)\) with probability \(1/5\), and
\((1,2,0,0,0)\) otherwise. Losses are zero on rounds 1 and 5.
On rounds 2--4 one uniform expert, independent of the delays, has loss
zero and the other has loss one. Both counts equal one at round 2.
There is no benefit to requesting round 1. If the learner skips round 2,
it can request round 3 and learn the good expert in time for round 4.
Its mean regret is then \(1\). Requesting round 2 instead saves \(1/2\)
if the delay is zero and costs an extra \(1/2\) if it is two. These are
the best continuation costs: until a vector from rounds 2--4 arrives,
the good expert remains uniform.

With only the first bit early, even a yes puts probability just \(3/7\)
on the short order; skipping is optimal. With both bits early, \((1,0)\)
certifies the short order and occurs with probability \(1/10\). On
\((1,1)\) the short order has probability \(3/11\); on a no it is
impossible. Requesting exactly on \((1,0)\) gives best expected regret
\(1-(1/10)(1/2)=19/20\), on the very same law.

\begin{proof}\emph{A finer bound with reports and known \(T\).}
Only \(Y_t\) is needed before commitment. The largest feasible number of occupied scales is \(\lfloor\log_2(T+1)\rfloor\): using \(s\) costs at least \(1+2+\cdots+2^{s-1}=2^s-1\), attained by taking these delays once each.
Use the weight of the intervals still open before prediction; write its peak as \(b_*\):
\[
 b_t=\sum_{i\in A_t}\frac1{1+d_i},\qquad b_*=\max_{t\le T} b_t .
\]
Past reports give \(b_t\); the learner never needs \(b_*\). Let the current level \(H\) be the
smallest power of two at least \(\max\{1,b_1,\ldots,b_t\}\). A change of level
starts a new phase. These boundaries are deterministic on a fixed input.
Appendix~F of \citet{ryabchenko2026} doubles a backlog estimate and clears
its tracking set. \citet[Alg.~1, Lem.~5]{xiang2026} charge pending items
at a clock boundary and preempt them. Our load is weighted and an old
request must stay until delivery.

\emph{How to restart.} If an earlier request still occupies the slot, predict
uniformly and decline through its delivery round. Keep reading the duration
reports and updating the level while waiting. Ignore the old loss when it
arrives. Once free, start Hedge and the proposal record empty. In the
remaining rounds of this phase, keep a yes with independent probability
\(1/(2H)\), even while busy. Admit a proposal by \eqref{eq:admit} using
only proposals from this active part of the phase. A blocked proposal can
still block later rounds there. Use \eqref{eq:predict} with
\(\eta=1/\sqrt{TH}\) and only losses delivered from the active part.

\emph{Active rounds.} Condition on the observed history just before the
phase's first prediction. The expiry of any pending request is known, so
the active part \(I\) is a fixed suffix, possibly empty. Its service and
thinning coins are fresh. Within \(I\), proposals have means
\(a_t=1/[2H(1+d_t)]\). After commitment the report gives the weight
\(1/p_t\). Here \(p_t=a_t q_t\) is the admission probability given the
phase-start history, not the unconditional probability in the full run, and
\[
 q_t=\prod_{i\in A_t\cap I}(1-a_i)
 \ge 1-\sum_{i\in A_t\cap I}a_i\ge 1-b_t/(2H)\ge1/2.
\]
Thus \(V_{\mathrm{obs}}\le4H\sum_{i\in I}(1+d_i)\le8HT\).
With delays clipped to the end of \(I\) only for counting overlaps,
\(V_{\mathrm{replay}}\le\sum_{i\in I}d_i/(2H)\le T/(2H)\).
Theorem~\ref{lem:calibration} now bounds the conditional expected excess
loss against any fixed expert by \((\ln 2+4+1/8)\sqrt{TH}\). No delivery
time has changed.

\emph{Waiting rounds.} At a deterministic phase start \(u\), an old
request from \(i\in A_u\) costs at most \(i+d_i-u+1\le d_i\) waiting
rounds. On the fixed input, the unconditional probability of issuing that
request is at most \(1/[2(1+d_i)]\): it needs a fresh yes and a thinning
coin with success probability at most \(1/2\). Thus the expected wait is
at most \(|A_u|/2\). If \(k=|A_u|\), the \(k\) ages \(u-i\) are distinct
positive integers, so \(k(k+1)/2\le\sum_{i\in A_u}d_i\le T\).
Waiting therefore costs at most \(\sqrt{T/2}\) in expectation per phase.
This even allows charging the same request at several boundaries.
For example, with \(d=(3,2,1,0,0,0)\) the load first exceeds one at
round 4. Each earlier interval ends there. Any positive proposal among
the first three forces a wait on round 4, with probability
\(1-(7/8)(5/6)(3/4)=29/64\).

Sum both costs against the same expert in every phase. Distinct levels
are powers of two, so \(\sum_H\sqrt H\le\sqrt{H_{\max}}/(1-2^{-1/2})\)
and \(H_{\max}\le2\max\{1,b_*\}\). The result is \(O(\sqrt{T(1+b_*)})\).
Within a scale \([2^h,2^{h+1})\), open intervals have at most \(2^{h+1}-1\)
distinct ages and weight at most \(1/(1+2^h)\) each. Each occupied scale
therefore adds less than two to \(b_t\); zeros add nothing. This proves the
claimed upper bound for every \(s\) with the same policy. For the list
containing one copy of each \(2^0,\ldots,2^{s-1}\) and otherwise zeros,
\(b_*<\sum_{h\ge0}2^{-h}=2\) for every ordering. The policy gets
\(O(\sqrt T)\) without being told which list it faces.
\end{proof}

\emph{The peak is not a converse for each schedule.} Put
\(m=\lfloor\sqrt T\rfloor\) and start with \(m,m-1,\ldots,1\), followed by zeros
(\(T\ge4\)). The raw sum \(m(m+1)/2\) fits the budget. At \(m+1\) all
first \(m\) intervals are open and \(b_{m+1}=\sum_{j=1}^m(1+j)^{-1}\).
Yet declining the first \(m\) requests and running ordinary Hedge on the
remaining zero delays costs \(O(m+\sqrt T)\) for every loss sequence
in this order. A large peak alone need not make an order hard.

\emph{A fixed rule for the quadratic cost in Table~\ref{tab:signals}.}
The restarted policy uses segment-specific weights, not one proposal rule
from \eqref{eq:signal-cost}. For that certificate take the public maximum
\(s=\lfloor\log_2(T+1)\rfloor\), put \(L=4(1+s)\), and keep each yes
with probability \(1/L\) throughout play. Now \(q_t\ge1-b_t/L\ge1/2\),
\(V_{\mathrm{obs}}\le2L(T+D)\), and \(V_{\mathrm{replay}}\le\eff/L\)
since \(a_i\binom{\delta_i}{2}\le\delta_i/(2L)\).

\paragraph{One input law, fixed before play.}
Suppose \(T\ge2^{16}\) and \(s\ge6\). The block parameters are
\(g=\min\{s-3,\lfloor(\log_2T)/8\rfloor\}\),
\(m=2^g,\ M=m^2,\ N=\lfloor T/(16M)\rfloor\). In each of \(N\) blocks of
\(m\) rounds, round \(m+1-j\) \emph{up} to a power of two to get the
regular duration \(k_j=2^{\lceil\log_2(m+1-j)\rceil}\). All intervals
cover the first round after their block. We do not clear the slot between blocks.
Independently mark one position per block, with probabilities
\[
 w_j=\frac{1}{\harm(1+k_j)},\qquad \harm=\sum_{j=1}^m\frac1{1+k_j}.
\]
Duration \(1\) occurs once; \(2^h\) occurs \(2^{h-1}\) times for \(1\le h\le g\).
Thus \(1/2+g/3\le\harm=1/2+\sum_{h=1}^g2^{h-1}/(1+2^h)\le1/2+g/2\).
Replace the marked duration by \(M\). In the fair reference, block losses
are independent fair complementary bits \((X_t,1-X_t)\); later losses are
zero. Marks are independent of these bits and of both random tapes.

\emph{One public list for every experiment.} Reserve \(N\) copies of the
whole regular block (with its repetitions), \(N\) further entries of length \(M\),
and one of length \(A=2^{\lfloor\log_2(T/2)\rfloor}\in(T/4,T/2]\).
Pad to length \(T\) with zeros and reveal the unordered list. All positive
entries are powers of two; there are at most \(g+3\le s\) distinct positive values.
Since \(k_j\le m\), the raw sum is \(A+N(M+\sum_j k_j)\le A+2NM\le5T/8\).
In a marked block use \(M\) in place of the chosen \(k_j\), saving
that copy of \(k_j\) for the tail. A regular test block instead saves its
copy of \(M\). A trap uses \(A\) at its chosen position and ends the blocks
there. Through round \(L=Nm+A\), fill unspecified
durations with zeros. After \(L\), put the unused positive entries in
sorted order, then zeros. Even the entire positive list fits there:
\(L+N(m+1)+1\le A+3Nm+1\le T\) since \(Nm\le T/16\).
No positive value is used more often in the blocks than it appears on
the list. This completes the regular test below as well. The tail starts
after every loss-bearing round of a marked or trap test.

Write \(p(k)=1/(1+k)\). In the private-bit problem set
\(a=p(M)/\harm\). Choose \(\epsilon=1/(4\sqrt{1+2Na})\).
Publish the following law, but not the branch or any of its draws.
Each of the three branches has probability \(1/3\).
\begin{enumerate}
\item \emph{Trap.} Pick a block \(b\) uniformly and a position \(j\)
with probability \(w_j\), independently. Earlier blocks have independent
marks as in the fair reference; positions before \(j\) in block \(b\)
are regular. Put \(A\) at \(t=(b-1)m+j\). Losses through \(t\) are
independent fair complementary bits. For the next \(A\) rounds an
independent uniform expert \(I\) has loss zero and the other loss one;
later losses are zero. The tail uses the list rule above.
\item \emph{Tilted marks.} Draw a uniform sign \(\theta\in\{-1,1\}\)
and one independent mark per block as before. Conditional on these
draws the block loss bits are independent: \(X_t\) has mean
\((1+\theta\epsilon)/2\) at a mark, \(1/2\) elsewhere. Tail losses are zero.
\item \emph{Fair control.} Fix any one ordering of the same list and
use independent fair complementary losses on all \(T\) rounds.
\end{enumerate}
Draw the whole input independently of both random tapes. The
\emph{fair reference} used in the proof has the schedule of tilted
marks but uses \(\epsilon=0\). It is not the fair control. Fix any
policy that knows the law but not the branch. Run that same policy,
with the same public information, in the reference and in each test.

\begin{lemma}[Harmonic contention]\label{lem:harmonic}
In block \(b\), keep the reference history from previous blocks,
including any pending request, but make this block regular. Let \(u_{bj}\)
and \(v_{bj}\) be the probabilities of an actual request when only the
current symbol at \(j\) is forced to one or zero. Both average over the
incoming history, including slot occupancy; the bounds are not conditional
on each realized history. Let \(n\) be the expected
number of requested marks in the fair reference, and \(q\) the probability
of actually requesting the trap, conditional on the trap branch. Then
\[
 \sum_j w_j u_{bj}\le 1/\harm,\qquad n\le N(a+q).
\]
\end{lemma}
\begin{proof}
\emph{Which history is averaged?} In the experiment with block \(b\)
regular, let \(H_{bj}\) be the history through the prediction at position
\(j\), with law \(\mu_{bj}\). Its sigma-field \(\mathcal F^-_{bj}\)
contains the public list, the learner's tape, past service bits, requests, exact reports,
expiry notices, delivered losses and current occupancy. It does not
include today's cutoff or bit, undelivered losses, or a separate label
for the mark. The learner may infer the mark's position: if the first
\(m-1\) reports in a marked block are regular, the last position is marked.
For this history \(h\), write \(r_y(h)\) for the request response if the
next symbol is set to \(y\); it is zero when busy. Thus
\(u_{bj}=\int r_1\,d\mu_{bj}\) and \(v_{bj}=\int r_0\,d\mu_{bj}\).
The fresh cutoff is independent of \(H_{bj}\). The regular intervals
overlap, so summing the actual request probabilities gives
\[
 \sum_j \frac{u_{bj}+k_jv_{bj}}{1+k_j}\le1,\qquad
 \sum_j w_j u_{bj}\le 1/\harm .
\]
The inequality averages over each position's own law \(\mu_{bj}\).
In the first regular block \(k=(4,4,2,1)\), request at the first yes.
The four forced-yes probabilities are the chances of hearing no earlier
yes: \((1,4/5,16/25,32/75)\). Their weighted mean is \(118/185\le30/37=1/\harm\).
On the all-no path each prefix instead gives response one to a forced yes:
their weighted mean is \(1>30/37\). In the marked reference, condition on the current
block's mark being at \(j\). This leaves previous blocks unchanged by
independence, and all earlier positions in this block are regular. Thus its two forced-symbol response
probabilities at \(j\) are precisely \(u_{bj},v_{bj}\); the coupling stops
at commitment, before disclosure.

\emph{What can distinguish a mark from a trap?} Conditional on the trap
being at \(b,j\), its past also has law \(\mu_{bj}\). With the same
cutoff, the two replies differ only when \(M\le Q_t<A\). Write
\(\langle f\rangle=N^{-1}\sum_{b,j}w_j f_{bj}\) for the average over
the sampled block and position. The mark's hit probability \(n/N\)
is \(\langle p(M)u+(1-p(M))v\rangle\); the trap's hit probability \(q\)
has \(p(A)\) in place of \(p(M)\). Subtracting gives
\[
 n/N-q=(p(M)-p(A))\langle u-v\rangle\le p(M)/\harm=a .
\]
Here \(v_{bj}\ge0\) and \(\langle u\rangle\le1/\harm\). A policy can
prefer a no. Neither monotonicity in the reply nor agreement after the
duration report is needed.
\end{proof}

\begin{proof}\emph{What each branch costs.}
The argument below uses only \(n\le N(a+q)\) and
\(a=\beta/(1+M)\) with \(\beta\ge1/\harm\).
This lets us use the same test with another early signal.
In the trap branch compare to \(I\) throughout. Excess loss through
the trap round is zero in expectation \emph{without conditioning on a hit}.
On a hit the slot stays occupied through \(t+A\le L\); nothing the
learner sees during those predictions reveals \(I\). The next \(A\)
rounds cost \(A/2\) in expectation on a hit, and have nonnegative
excess on a miss. Thus trap-branch expected regret is at least \(Aq/2\).
Why not condition the earlier excess on a hit too? Fix \(T=2^{16},s=6\)
and the trap at round 6. Request round 4, predict expert 1 there and
predict uniformly on the other rounds through 6. Request the trap only
if round 4 has returned \((0,1)\); make no other requests. A hit selects
a past loss of zero for expert 1. Against the independent expert \(I\),
expected excess through round 6 is \(-1/2\) on a hit, but zero unconditionally
in this fixed-position test.

In the tilted branch compare to expert 2 under \(P_+\) and expert 1
under \(P_-\). Each comparison has nonnegative expected excess:
regular bits are fresh and fair; at a mark the excess is \(\epsilon\)
times the mass on the worse expert in conditional expectation.
In the control, prediction precedes each fresh sign. The learner
loses \(T/2\) in expectation, while the best expert saves at least
\(\sqrt{T/12}\) by the sign bound in Appendix~\ref{app:budget}.
Thus no branch can offset another \emph{in expectation}; regret
need not be nonnegative on each input. In particular, even a learner
receiving both bits early incurs at least \(\sqrt{T/12}/3\) under this law.

If \(q>a\), the trap's contribution alone is at least \(Aa/6\).
Otherwise \(n\le2Na\). Sample a block uniformly, independently of play.
Let \(\tau\) be its marked round and \(X=x_\tau(1)\). Give the analyst,
not the learner, the sampled block, all mark positions, and the learner
and service random tapes. These initial data have the same law in the
fair reference and either tilt. They fix the delay schedule and \(\tau\);
the learner need not recognize a mark. Stop the record at the prediction
on round \(\tau\), before its signal or any end-of-round delivery.

Given the initial data and earlier deliveries, actions and notices up to
the next delivery or the stop are determined. No scalar loss is observed.
Let \(J_\tau\) be the requested marks \(i\) with \(i+d_i<\tau\), and
\(N_{\mathrm{del}}(\tau)=|J_\tau|\). On any stopped record, the
likelihood ratio of tilt \(\theta\in\{-1,1\}\) to the fair reference is
\(\prod_{i\in J_\tau}[1+\theta\epsilon(2X_i-1)]\): regular bits have
the same law, and no undelivered bit enters. Whether a given bit is
delivered before the stop is determined without seeing that bit.
Under the reference it is still fair when revealed, so its expected
negative log factor is \(-\tfrac12\ln(1-\epsilon^2)\). Summing over
deliveries, with \(N_{\mathrm{del}}(\tau)\) at most the full run's
number of requested marks, gives
\begin{equation}\label{eq:marked-prediction-kl}
 \operatorname{KL}(P_0^\tau\|P_\pm^\tau)
 =-\tfrac12\ln(1-\epsilon^2)\,\E_0 N_{\mathrm{del}}(\tau)
 \le n\epsilon^2\le1/16 .
\end{equation}
The learner transcript cut at \(\tau\) has the same KL: a vector from
\(i\) delivered at \(u<\tau\) is marked exactly when \(u-i=M\), since
\(k_j<M\). The marked zeros and ones recover the product. Only the analyst
needs to know when to cut. Keeping just \(X\) can lose information: a
constant predictor can still receive a marked bit. By Pinsker each tilt
is within \(1/4\) of the reference in total variation. Regular rounds
add zero expected excess. Averaging the signs at marks sampled from
\emph{all} blocks, not just requested marks, gives at least
\[
 (\epsilon N/2)\{\E_+ X+\E_-(1-X)\}\ge\epsilon N/4 .
\]
Its contribution to the law's mean is at least \(N/(48\sqrt{1+2Na})\).

Here are the scales of the two bounds, including the rounding in \(N\).
Since \(m\ge4,\ T\ge m^8,\ M=m^2\) and \(\harm\le m\), we have
\(N\ge T/(32m^2)\), \(a\ge1/(2m^3)\), and \(Na\ge m^3/64\ge1\).
In the first case \(A>T/4\) and \(Ta\ge T/(2m^3)\ge\sqrt{Tm}/2\ge\sqrt{T/\beta}/2\).
In the second case \(N/\sqrt{1+2Na}\ge\sqrt{N/(3a)}
\ge\sqrt{T/(96\beta)}\). Both give mean regret at least
\(\sqrt{T/\beta}/(48\sqrt{96})\).
For the private bit \(\beta=1/\harm\).
Here \(1+g=\Theta(1+s)\) because \(s\le\log_2(T+1)\), so
\(\harm=\Theta(1+s)\). If \(s<6\) or \(T<2^{16}\), then \(1+s\)
is bounded; use zero delays and the fair control alone.
For any learner the mean just bounded is an average of its
\(\E_{\mathrm{learner,service}} R_T(d,\ell)\) over finitely many inputs.
At least one fixed input attains the bound. This input may depend on
the learner; the law does not. Neither random tape is fixed.
\end{proof}

For the stated range of \(s\), the same class rates hold if at most \(s\) \emph{distinct positive delays}
are allowed: this implies the scale bound, and the hard list uses only
powers of two. The late-message simulation in Appendix~\ref{app:cutoff}
works on each fixed input, also when its unordered list is supplied.

\subsection{Both bits early: why counting every open round fails}\label{app:padded}

Let \(K=2\) and \(u=\lfloor T/2\rfloor\ge2^{16}\). Run the preceding
construction at horizon \(u\), using \(g=\lfloor(\log_2u)/8\rfloor\),
\(m=2^g,\ M=m^2,\ N=\lfloor u/(16M)\rfloor\) and trap length
\(A=2^{\lfloor\log_2(u/2)\rfloor}\in(u/4,u/2]\).
Following the common expiry in \citet[Ex.~8]{thune2019}, prepend \(B=m^3\)
zero-loss rounds with \(d_i=T-i\) for \(i\in P=[B]\). Here the prefix
changes the service's message on the later blocks. Reveal \(T\), the
prefix with its losses and durations, and the common unordered delay list.
Even if declined, every prefix index stays open through round \(T\).
Since \(B\le u^{3/8}\le u/2\), every start in the middle \(u\) rounds
expires by \(B+u+A\le T\); the trailing zero-delay rounds expire immediately.
Outside \(P\) the raw delays sum to at most \(5u/8\), so taking \(S=P\)
in Theorem~\ref{thm:anytime} gives \(O(\sqrt T)\) on every such stream.

Use the three equally likely branches above, now inside the padded
stream. The prefix losses are zero in \emph{every} branch. For the fair
control fix a legal ordering of the middle list, keeping the trailing
zero durations; use fresh fair losses on all \(T-B\) post-prefix rounds.
Set \(a=2p(M)/\harm\) and publish the same formula
\(\epsilon=1/(4\sqrt{1+2Na})\) with this value of \(a\). Use this
one input law for all four protocols in the second row of
Table~\ref{tab:timing-count}, even with exact reports.
To bound requests for the total count, fix a block and a position \(j\).
Compare a regular test block, the marked block \emph{conditional on its
mark being at \(j\)}, and the fixed-position trap at \(j\).
Couple their histories through the prediction at \(j\): earlier draws
match, including the prefix and any pending request. Thus the count
\(h=\sigma_t\ge B>M\ge k_j\) and the response to each possible bit
pair agree on the matched history. Today's cutoff is still fresh.

\emph{Requests on a yes.} Under the regular block let \(b_j\) be the
probability of an actual request with \((Y_t,W_t)=(1,0)\), averaged over
that position's history. The regular intervals overlap, so
\(\sum_j b_j\le1\). Given the history, the symbol \((1,0)\) has
probability \(p(k_j)-p(h)\) on the regular round and \(p(M)-p(h)\)
on the mark. Since \(p(M)\le p(k_j)\),
\[
 p(M)-p(h)\ \le\ \frac{p(M)}{p(k_j)}\,[p(k_j)-p(h)] .
\]
The response to that pair is the same before the duration report.
Integrate over the matched histories, then weight by \(w_j\):
requests on this pair contribute at most \(p(M)/\harm\) per mark.
The other yes pair, \((1,1)\), has probability \(p(h)\le p(B)\);
this too is at most \(p(M)/\harm\), since \(\harm\le m/2\) and
\(\harm(1+M)\le1+B\). This charges rare cutoffs only at a tested mark,
not over the whole stream.

\emph{Requests on a no.} With the same cutoff, \(Y_t=0\) on the mark
implies \(Q_t<M\le A\), hence \(Y_t=0\) on the trap. The second bit
is unchanged because \(h\) uses only the past. A request on a no at
the mark is therefore also a hit when the random trap is at that
position. Average over a uniform block and \(j\) with weights \(w_j\):
the mean no contribution per mark is at most the trap-branch hit probability
\(q\). No ordering between \(A\) and \(h\) is needed.

\emph{Testing.} Thus the fair reference has \(n\le N(a+q)\) for
\(\beta=2/\harm\). With the marks and service tape in the analyst's
record, both bits are determined by the schedule. The prefix adds no
divergence. Only marked losses delivered before the sampled prediction
enter \eqref{eq:marked-prediction-kl}.
The trap and tilted branches give the preceding two-case bound, with
\(u\) in place of \(T\). The mean under the public law is at least
\(\sqrt{u/\beta}/(48\sqrt{96})=\Omega(\sqrt{T\log T})\);
some fixed input in its support therefore attains this bound.
Against the age service the control alone contributes at least
\(\sqrt{(T-B)/12}/3\). The other branches have nonnegative expected
excess by the same fixed-expert comparisons, regardless of the service.

\emph{One law for all four cells.} First give exact reports. A policy
seeing only \(Y_t\) is a special case of an early total-count policy:
it ignores \(W_t\). Its regret therefore obeys the same lower bound.
For either late count the direction is different. On each fixed input
a \(Y_t\)-only learner can simulate any late-count policy by sampling
the missing cutoff \emph{after} commitment, conditional on \(d_t,Y_t\)
(Appendix~\ref{app:cutoff}). This preserves regret on that input, so
also under this very law. We do not need an early total bit to reveal an
early age bit. Removing exact reports only restricts each policy class.
For the reverse bounds use Theorem~\ref{thm:anytime} for early age and
\eqref{eq:first-bit-skip} for the other cells. Both are valid without
reports, even if the prefix is not disclosed: every supported stream
belongs to \(\mathcal H_T\) with \(S=P\). This proves both the
class minimax and the known-law claims in the second row for \(u\ge2^{16}\).
For smaller \(u=\lfloor T/2\rfloor\), \(\ln(2T)\) is bounded by an
absolute constant: use zero delays and fresh fair complementary losses
on all \(T\) rounds. The same fair-control bound gives every column.

\section{Proposal calibration and the revealed cutoff}\label{app:cutoff}

\begin{proof}\emph{of Theorem~\ref{lem:calibration}.}
Fix the losses and delays. An earlier positive proposal still covering
\(t\) rules out a request at \(t\); in particular two requests never
overlap. Independence gives the marginal \(p_t=a_tq_t\). The learner
checks the current proposal against the latest expiry of a past positive
proposal. After deciding, the reports let it compute the weight.

We prove a stronger bound that includes a choice made only in the analysis.
Let \(r(J)=\prod_{i\in J}(1-a_i)\), \(r_s(J)=r(A_s\cap J)\), and set
\[
 H_t(J)=1-r(J)+\frac{\eta r(J)}{2p_t}
 +\frac{\eta r(J)}4\sum_{s\in O_t}
 \left(\frac1{r_s(A_t)}-\frac1{r_s(J)}\right).
\]
Then \(\E R_T\le(\ln K)/\eta+\sum_t\min_{J\subseteq A_t}H_t(J)\).
The empty and full sets give the two bounds of the theorem. A minimizer
is a prefix of \(A_t\) in start-time order (Appendix~\ref{app:split}).

Write \(A=A_t\) and fix \(J\subseteq A\) without using the proposal coins.
Let \(E_B=\{Z_i=0\text{ for every }i\in B\}\), and put \(r=r(J)=\PP(E_J)>0\).
As in Section~\ref{sec:blocked-charge}, \(f_t=\ip{x_t}{\ell_t}\) and
\(\E\ip{y_t}{g_t}=\E[f_t\mid E_A]\): the current coin is fresh and
the actual and virtual predictors agree on admission. Split the actual
loss according to \(E_J\), not the virtual mix loss \(m_t\). Since
\(0\le f_t\le1\) and \(m_t\ge0\),
\[
 \E[f_t-m_t]\le 1-r
 +r\bigl(\E[f_t\mid E_J]-\E[f_t\mid E_A]\bigr)
 +r\,\E[\ip{y_t}{g_t}-m_t].
\]
Indeed, the omitted terms are \(\E[(f_t-1)\mathbf1_{E_J^c}]\) and
\(-(1-r)\E m_t\), both nonpositive. The last expectation is
\emph{unconditional} and at most \(\eta/(2p_t)\) by the Hedge calculation.

For the middle term use one tape of independent coins. Force the coins
in \(J\) to zero on one copy, and those in \(A\) on the other. Each copy
has its stated conditional law. At an expired index \(s\in O_t\),
\(s\notin A\): no copy erases its own proposal, and the second copy
removes at least as many of its blockers. Thus \(U_s^A\ge U_s^J\)
on each tape. Both copies retain the original \(p_s\); independence gives
\[
 \E[(U_s^A-U_s^J)/p_s]=1/r_s(A)-1/r_s(J).
\]
The difference of the delivered sums is nonnegative in each coordinate,
and its largest coordinate is at most \(\sum_{s\in O_t}(U_s^A-U_s^J)/p_s\).
Hedge stability (Section~\ref{sec:coupling}) bounds the \emph{absolute}
change in prediction loss by \(\eta/4\) times that sum.
This proves \(\E[f_t-m_t]\le H_t(J)\). Minimize for each \(t\); then
telescope the mix losses and use \(\E g_t(j)=\ell_t(j)\) for the best
fixed expert.

For \(J=A\) the difference of products vanishes and \(r/p_t=1/a_t\).
For \(J=\varnothing\) the difference is \(1/r_s(A)-1\), at most
\(q_*^{-1}\sum_{i\in A_s\cap A}a_i\) by the union bound and \(r_s(A)\ge q_*\).
A blocker \(i\) occurs only for pairs \(i<s<t\le i+\delta_i\), at most
\(\binom{\delta_i}{2}\). This gives both bounds in \eqref{eq:proposal-cost}.

Under the two-sided condition, the intervals in \(A_t\cup\{t\}\) all
cover \(t\); hence \(d_i+\sigma_i\ge |A_t|\) for every \(i\in A_t\).
The upper envelope gives \(q_t\ge1/\mathrm e\) by the clique argument
of Lemma~\ref{lem:schedule}, also when \(A_t\) is empty. The lower
envelope and \(\sum_t\sigma_t=\eff\) give
\(\sum_t1/p_t\le\mathrm e(T+D+\eff)/\alpha\).
Finally \(a_i\binom{\delta_i}{2}\le\delta_i/2\). Substitute these bounds.
\end{proof}

\paragraph{Why bounded congestion alone is insufficient.}
Consider an announced-duration proposal rule that sets \(a_1=1/4\)
and \(a_t=1/[4(1+d_t+\sigma_t)]\) thereafter, with independent coins.
On \emph{every} schedule it satisfies the lower envelope with
\(\alpha=1/4\) and \(\sum_{i\in A_t}a_i\le1/2\): index 1 contributes
at most \(1/4\), and every other active \(i\) contributes at most
\(1/[4(1+|A_t|)]\). In particular \(q_t\ge1/2\).
Yet take \(d_1=T-1\), all other durations zero, \(\ell_1=(0,0)\)
and \(\ell_t=(0,1)\) thereafter. With probability \(1/4\) the first
request occupies the only slot throughout, so Hedge stays uniform.
Off this event its excess over expert 1 is nonnegative. Therefore
\(\E R_T\ge(T-1)/8\) although \(D=T-1\). The missing control is on the
duration of a \emph{single} blocker that distorts many predictions.
This refutes sufficiency for this scheduler and predictor; announced
durations themselves of course permit the fast rate.

\paragraph{What two early answers can attain.}
Let \(r=\sigma_t\) be the total count, known from past notices even on declines,
and fix the harmonic tail \(p_k=\PP(Q_t\ge k)=1/(1+k)\).
The target at delay \(d\) is \(F_r(d)=1/(1+r+d)\).
If both answers are yes, propose with probability \(\beta_r=(r+1)/(2r+1)\)
using a fresh coin, even while busy; otherwise do not propose.
The two answers test the \emph{same} cutoff, so the proposal probability satisfies
\[
 a(d)=\frac{\beta_r}{1+\max\{d,r\}},\qquad
 \frac{a(d)}{F_r(d)}=\beta_r\left(1+\frac{\min\{d,r\}}{1+\max\{d,r\}}\right)
 \in[\beta_r,1].
\]
The ratio is \(\beta_r\) at \(d=0\) and \(1\) at \(d=r\). A fair coin
in place of \(\beta_r\) suffices for a uniform factor \(1/2\).
On fixed inputs the counts are deterministic and the proposals independent.
With reports, \(a_t,q_t\) are known after commitment, so
Theorem~\ref{lem:calibration} applies. For the regret rate without
reports or a known horizon, Appendix~\ref{app:notices} uses the fair coin.

\paragraph{Why knowing the count is not enough.}\phantomsection\label{par:one-bit-envelope}
Fix an integer \(r\ge2\) and \(T=2r^2\). Start with delays
\(r,r-1,\ldots,1\), permute \(0,r-1,r^2-1\) in the next three rounds,
then pad with zeros. Every order has the same delay list and \(D\le T\).
At round \(r+1\) all \(r\) earlier rounds are still open. Fix identical past
losses. Even given past duration reports and the unordered list, the learner
has the same distribution of histories in all orders before today's bit.
Let \(b_1,b_0\) be its probabilities of \emph{proposing} if that bit is
forced to yes or no, averaged over this common past. A proposal need not
be admitted. With a fresh private cutoff the proposal probability is
\(a(d)=p b_1+(1-p)b_0\), \(p=1/(1+d)\). The three delays give
\(p=1,1/r,1/r^2\). Since \(a\) is affine in \(p\),
\[
 a(r-1)=\frac{a(0)+r\,a(r^2-1)}{r+1}\le\frac{2}{(r+1)^2}
 \quad\text{if }a(d)\le\frac1{1+r+d}\text{ at the two ends.}
\]
At the middle delay the target is \(1/(2r)\); the ratio is at most
\(4r/(r+1)^2\), tending to zero. The pair \(b_1=1/(r+1)\),
\(b_0=1/(r+1)^2\) attains this bound on the three choices. They rule
out a uniform positive calibration factor, not a regret rate. The latter
requires the repeated tests in Appendix~\ref{app:private}.

\paragraph{Why two early answers cannot do better.}\phantomsection\label{par:pair-factor}
Fix \(r\ge1\). Suppose a rule never exceeds \(F_r(d)\) at count \(r\).
Can it guarantee \(a(d)\ge\alpha F_r(d)\) there for some fixed
\(\alpha>\beta_r\) on every input?
Use the same prefix \(r,\ldots,1\), now permuting \(r,m,m^2\) in the next
three positions, for any integer \(m>r\). Pad with zeros to any
\(T\ge\max\{r+3,r(r+1)/2+r+m+m^2\}\); thus \(D\le T\).
Fix the same losses. Before the two answers at round \(r+1\), even a
learner given the list and past reports has the same history law in every
order. For each answer pair, force that pair and average the rule's response
over this common history, including its private randomness. For \(d\ge r\)
the three pairs \((1,1),(0,1),(0,0)\) have probabilities
\(p_d,p_r-p_d,1-p_r\). The cutoff is fresh, so \(a(d)\) is affine in \(p_d\).

Thus \(a(m)\) interpolates between \(a(r)\) and \(a(m^2)\), with weight
\(\lambda=(p_m-p_{m^2})/(p_r-p_{m^2})\le p_m/p_r\) on \(a(r)\).
Using the upper envelope at the two ends gives
\[
 \frac{a(m)}{F_r(m)}\le
 (1+r+m)\left(\frac{\beta_r}{1+m}+\frac{1}{1+r+m^2}\right)
 \ \longrightarrow\ \beta_r .
\]
The rule may depend on the list and \(T\): the bound holds separately for
each \(m\). Thus \(\beta_r\) is optimal over all horizons at count \(r\);
at \(r=0\) the first bit already attains the target. Taking the infimum
over counts gives \(1/2\), for proposals, not actual requests.

Seeing \(Y_t,Q_t\) attains \(F_r(d)\) exactly. On a yes with \(Q_t=k\),
propose with probability \(H_{rk}=(k+1)(k+2)/[(k+r+1)(k+r+2)]\), and never
on a no. Multiplying by \(\PP(Q_t=k)=1/[(k+1)(k+2)]\) and summing over
\(k\ge d\) telescopes to \(F_r(d)\). The same proposal needs only two bits
if we change the service: keep \(Y_t\), and instead of comparing \(Q_t\) to
\(r\), send a fresh coin with mean \(H_{r,Q_t}\). Propose on two yeses.
This reproduces the proposal, not everything a learner could do with \(Q_t\).

\paragraph{Can the extra bit ignore the count?}\phantomsection\label{par:count-blind}
Suppose the service still sends \(Y_t\), but its second bit is drawn with
probability \(h(k)\) given \(Q_t=k\), using private fresh randomness and
no other input. The learner still knows \(r\). No such bit gives exact
calibration on all schedules. This uses the classical one-step fact that
an action probability is a weighted sum of the probabilities of the
observed messages \citep[Sec.~2, Lemma~10]{bertschinger2014}; the weights
are the learner's response probabilities. Here we must realize the
different delays with the same past.

Take \(T=9\) and one list made of \((0,0,1,2)\), \((0,1,2,3)\), and a
zero, of total delay nine. From the first group choose the prefix
\((0,0),(0,1)\), or \((2,1)\) to give count \(r=0,1,2\) on round three.
Put any \(d=0,1,2,3\) from the second group there and append the rest;
keep the losses fixed. At each count the past is common across \(d\).
Write \(u_{rz}\) for the difference in proposal probabilities on a yes
and a no at side bit \(z\), averaging each forced response over that past.
It does not depend on \(k\): the fresh cutoff and the service's private
coin are independent of the past (the coin's bias may depend on \(k\)).
Raising \(d=k\) to \(k+1\) changes \(Y_t\) only at \(Q_t=k\). Thus, for
\(k=0,1,2\), exact calibration would require
\[
 H_{rk}=\frac{F_r(k)-F_r(k+1)}{\PP(Q_t=k)}
        =(1-h(k))u_{r0}+h(k)u_{r1}.
\]
The right side has rank at most two. But the three rows of \(H\) are
\((1,1,1)\), \((1/3,1/2,3/5)\), and \((1/6,3/10,2/5)\).
Their determinant is \(1/300\).
The list, horizon and round are public and identical in all twelve cases,
so allowing \(h\) to depend on them does not help. This rules out exact
proposal probabilities for this encoder, not a regret rate.

\paragraph{What if the second bit arrives just after commitment?}
Fix \(h_t=\sigma_t\) throughout, or \(h_t=n_t\) throughout. Every index has
the same expiry date whether requested or not. Thus on a fixed input both
counts, and all the caps used for \(n_t\), are determined without any
service coins. Sharing the \(Q_t\)'s couples the two messages
identically at every round across delivery times. This coupling need
not give the same requests or observed losses. For the early total count
use the coin on two yeses; for the early age count use Theorem~\ref{thm:anytime}
with \(S=\varnothing\). Both meet the fair-loss lower bound of
Appendix~\ref{app:private}.

With exact reports, a learner seeing only \(Y_t\) before commitment can simulate \emph{any} policy that sees
the full cutoff just after commitment. Make the policy's request first.
After the report \(d_t\), draw a fresh private \(\widetilde Q_t\) from the
cutoff law restricted to its observed answer. For just the late bit there
is no need to draw a cutoff. Write \(d=d_t,\ h=h_t\), and let \(p(k)\)
be the known tail. The probability of sending a one is
\[
 \frac{p(\max\{d,h\})}{p(d)}\quad(Y_t=1),\qquad
 \frac{p(h)-p(\max\{d,h\})}{1-p(d)}\quad(Y_t=0).
\]
The numerators are joint probabilities; use only the branch that occurred,
never a zero denominator. In particular, if \(p(h)=p(d)\), copy \(Y_t\)
even when \(h\ne d\). The count is known from past notices. On a fixed
input today's cutoff is fresh, and the decision uses it only through
\(Y_t\). Conditioning also on the history, policy tape and decision
therefore leaves these probabilities unchanged.
Reports, notices and requested deliveries follow the fixed input and the
actual requests. Induction gives the same joint law of visible histories,
predictions and requests. The simulator is the same for every input:
it uses the report, not the hidden order. Averaging therefore preserves
the joint law with the input under any public prior. Conversely a late
policy can ignore the extra bit. This proves equivalence for late
disclosure with exact reports. Without reports the lower bound still
holds because the learner has fewer options, not because it can perform
this simulation. Matching the two marginals is not enough: for a tail
with \(p(2)=p(3)=1/2\), take \(h=2,d=3\). The real bits never disagree;
redrawing the late bit independently would make them disagree half the time.

To see the difference on the early side, take the public list \(\{0,1\}\).
On round one either count is zero, so the second bit is one. A learner seeing \(Q_1\) can request exactly
when \(Y_1=1,Q_1=0\). Its request probabilities for \(d_1=0,1\)
are \(1/2,0\). A learner seeing only the two early bits would have to
request with probability \(1/2\) on \(Y_1=1\) to match the first number.
It would then request with probability at least \(1/4\) when \(d_1=1\).

\begin{table}[ht]\centering
\caption{Other protocols and the quadratic certificate \eqref{eq:signal-cost}.
Two experts, one slot, known \(T\), \(D\le T\), no further scale restriction.
Rows 1--6 report \(d_t\) after each decision. Here \(W_t=W_t(\sigma_t)\).
Giving the unordered delay list does not improve these worst-case regret orders;
the cost column is without that advice.}\label{tab:signals}
\begin{tabular}{@{}llll@{}}\hline
Protocol & Signal timing & Minimax regret & Quadratic cost \(\Gamma_T\)\\ \hline
Same two bits & Both early & \(\Theta(\sqrt T)\) & \(\Theta(T)\)\\
Same two bits & \(Y_t\) early, \(W_t\) late & \(\Theta(\sqrt{T\ln(2T)})\) & \(\Theta(T\ln(2T))\)\\
Private bit & Only \(Y_t\) & \(\Theta(\sqrt{T\ln(2T)})\) & \(\Theta(T\ln(2T))\)\\
Revealed cutoff & \(Y_t,Q_t\) early & \(\Theta(\sqrt T)\) & \(\Theta(T)\)\\
Chosen query & Threshold reply early & \(\Theta(\sqrt T)\) & \(\Theta(T)\)\\
Fixed finite code & \(f(d_t)\), fixed across \(T\) & \(\Theta_f(T^{2/3})\) & \(\Theta_f(T^{3/2})\)\\ \hline
Expiry-only & Notices; no exact report & \(\Theta(T^{2/3})\) & ---\\
Announced & \(d_t\) before prediction & \(\Theta(\sqrt T)\) & ---\\ \hline
\end{tabular}\end{table}

\paragraph{One rule for the entire input class.}
For a protocol \(\mathsf S\) in rows 1--6 let \(\mathcal R_T^*(\mathsf S)\) denote its minimax regret without list advice. Let \(\pi\) range over loss-independent proposal rules implementable under \(\mathsf S\) that satisfy Theorem~\ref{lem:calibration} on every allowed schedule. The best uniform bound from that theorem is
\[
 \mathcal C_T(\mathsf S)=\inf_{\pi,\,\eta>0}\ \sup_{d:\,D\le T}
 \left[\frac{\ln2}{\eta}+\sum_{t=1}^T\min_{J\subseteq A_t}H_t^\pi(J;\eta)\right].
\]
The rule and rate are fixed before play; only the proof chooses \(J\).
Then \(\mathcal R_T^*\le\mathcal C_T\le2\sqrt{\Gamma_T\ln2}\): for the second inequality tune \(\eta\) to any uniform quadratic cost bound for \(\pi\), then take infima. Reversing the order would let even a constant code use a different table of coin biases \(1/[2(1+d_t^*+\sigma_t^*)]\) for each target \(d^*\). Each table is legal on all inputs, and costs \(O(T)\) on its target, but the learner cannot select the table after seeing the schedule.

Every rule pays \(\mathfrak P_T\ge T/2\). For a chosen query, use tail \(1/(1+\sigma_t+k)\) for \(k\ge0\) and put the remaining mass at \(-1\). This gives \(\alpha=1\), as does the revealed cutoff; two early answers give \(\alpha=1/2\) uniformly. With the second bit late or absent, keep each yes with probability \(1/[4(1+s)]\) for the largest allowed \(s\). Appendix~\ref{app:private} gives cost \(O(T\ln(2T))\); the regret lower bound forces the reverse order. Thus the quadratic bound already matches regret in five rows.

\paragraph{What the two charges miss.}\phantomsection\label{par:two-costs}
For any fixed finite code \(f\), taking \(a_t=a=1/(4\sqrt T)\) gives \(\mathfrak P_T=O(T^{3/2})\): distinct active ages give \(\sigma_t(\sigma_t+1)/2\le D\le T\), so \(q_t\ge1-a\sigma_t\ge1-\sqrt2/4\), and \(\sum_i\binom{\delta_i}{2}\le D^2/2\).
Conversely, take the \(m=\Theta_f(T)\) colliding short rounds followed by one long round of Corollary~\ref{cor:commit}. Put \(a_*=\max_{j\le m}a_j\) on this reference schedule. Observation costs at least \(m/(2a_*)\). Swap the long round with a maximizer \(j\), chosen from the rule's means, not its realized coins. The past and current code agree through proposal generation, including on busy rounds, so its unconditional mean is still \(a_*\). Here \(\delta_j=2m\) since \(j\le m\le T/4\). Replay alone costs at least \(a_*\binom{2m}{2}/4\). The larger cost is \(\Omega(m^{3/2})\), proving \(\Gamma_T(f)=\Theta_f(T^{3/2})\). This counts pairs under a long \emph{proposal}. The regret lower bound instead hides a uniform long round and charges an actual \emph{request}.

The blocked-round charge has a different limitation. Take \(d_t=1\) for \(t<T\) and \(d_T=0\). Then \(q_1=1\) and \(q_t=1-a_{t-1}\) for \(t>1\). For any admissible means and \(\eta>0\), dropping only the last sampling cost \(\eta/(2a_T)>0\) from the second bound in \eqref{eq:proposal-cost} leaves
\[
 \frac{\ln2}{\eta}+\sum_{i<T}\left(a_i+\frac{\eta}{2a_i}\right)
 \ \ge\ \frac{\ln2}{\eta}+(T-1)\sqrt{2\eta}
 \ =\ \Omega(T^{2/3}).
\]
For \(\eta\le T^{-2/3}\) use the first term; otherwise use the second. Yet a unit delay covers no pair of later rounds: \(a_t=1/2\) gives zero replay cost and \(\mathfrak P_T=2T-1\), hence an \(O(\sqrt T)\) bound. In the other direction, the constant rule of Corollary~\ref{cor:commit} gives \((\ln2+3/2)T^{2/3}\) by the blocked-round bound on \emph{every} budgeted schedule. Together with the regret lower bounds this proves \(\mathcal C_T=\Theta(\mathcal R_T^*)\) in rows 1--6 (constants may depend on \(f\)). Neither limitation is itself a regret lower bound.

\subsection{Choosing the split in Theorem~\ref{lem:calibration}}\label{app:split}

\paragraph{Why the oldest intervals suffice.}
Set \(A=A_t\), \(O=O_t\), \(u_i=1-a_i\) and \(c=\eta/4\).
The earlier indices are either active (\(A\)) or expired (\(O\)), requested or not.
Each \(i\in A\) covers \(s\in O\) exactly when \(i<s\), since it still covers \(t\).
Put \(v=\eta/(2p_t)-1+c\sum_{s\in O}1/r_s(A)\). Then
\[
 H_t(J)-1=v\,r(J)-c\sum_{s\in O}\prod_{i\in J:\,i>s}u_i .
\]
Start at \(v\) and read the earlier rounds in order. At an expired index
subtract \(c\); at an active \(i\), multiply by \(u_i\) if \(i\in J\).
The final value is the right-hand side: each subtraction is multiplied only
by later selected factors. Every future operation preserves order, so keeping
the smaller value at each choice attains the minimum. Multiply if the value
is positive and skip otherwise. It never increases, so this selects a prefix
in start-time order, not duration order. Ties can give other minimizers.
One pass to form \(v\) using prefix products and one to make the choices suffice.
Neither pass is part of the learner.

\paragraph{When a proper prefix improves the bound.}
Fix two experts and \(T\ge16\) divisible by four. Write \(h=T/2\).
Take \(d_1=h\), \(d_2=\cdots=d_h=1\), and all later delays zero, so
\(D=T-1\). On every input let \(a_1=b=T^{-1/2}\) and \(a_t=1/2\)
thereafter. The following comparison fixes this proposal rule, not a
particularly favorable choice of losses.

Take \(J=A_t\cap\{1\}\). A length-one interval cannot cover two
distinct later positions \(s,t\). Hence \(A_s\cap A_t\subseteq\{1\}\)
for \(s<t\): every difference of products in \(H_t(J)\) is zero.
We pay \(1-r(J)\le b\); after round one \(r(J)/p_t\le4\) since at
most one length-one blocker remains. At \(\eta=T^{-1/2}\) the first
round costs \(\eta/(2b)\) and the entire regret bound is \(O(\sqrt T)\).

Now take the cheaper of the two endpoints on \emph{each} round. For
\(T/4+2\le t\le h\), \(A_t=\{1,t-1\}\). The \(t-3\) expired
positions \(s=2,\ldots,t-2\), whether requested or not, all share blocker 1 with \(t\). Thus
\(H_t(\varnothing)\ge\eta(t-3)b/[4(1-b)]\), while
\(H_t(A_t)\ge1-q_t\ge1/2\). Summing these rounds and including
the initial potential gives at least
\[
 (\ln 2)/\eta+cT\min\{\eta\sqrt T,1\}
\]
for an absolute \(c>0\). If \(\eta\sqrt T\ge1\) the second term is
linear; otherwise the arithmetic--geometric mean inequality gives
order at least \(T^{3/4}\). Conversely, take only the empty endpoint
and \(\eta=T^{-3/4}\): each of at most \(T^2/2\) pairs costs at most
\(\eta b/[4(1-b)]\), and \(p_t\ge(1-b)/4\) except on round one.
Thus the optimized endpoint formula is \(\Theta(T^{3/4})\).

This is a separation between explicit bounds, not a lower bound on
regret or on all proofs using full replay. In fact, if \(Z_1=0\), full
replay on the same tape changes no delivered update: no short interval
covers both \(s\) and \(t\). Otherwise the change in prediction loss is
at most one. Bounding that change before summing over updates also gives
\(O(\sqrt T)\) here. The endpoint formula loses precision by counting
many effects of the same rare proposal separately.

\section{A growing deterministic alphabet}\label{app:growing}

On the class of Corollary~\ref{cor:commit} send the bit length of \(\min(d_t,T)\) after prediction (zero for zero). This takes \(\lceil\log_2(\lfloor\log_2 T\rfloor+2)\rceil\) bits in fixed width. For symbol \(j\) set \(h_t=2^j-1\). Since \(d_t\le T\), we have \(d_t\le h_t\le2d_t\).

Simulate the learner-chosen thresholds of Theorem~\ref{thm:anytime} on durations \(h_t\): the codeword determines the reply to every virtual query. Generate the virtual expiry notice at the end of round \(t+h_t\), even for a decline. Issue exactly the virtual requests. When a physical vector arrives early, keep it in memory but do not use it until virtual expiry. Since \(d_t\le h_t\), every virtual admission finds the real slot free; neither early arrivals nor the physical reports enter the predictor. As \(\sum_t h_t\le2T\), taking \(S=\varnothing\) gives \(O(\sqrt T)\), optimal even at zero delay.

\section{Testing or hitting the hidden delay}\label{app:trap}

\begin{proof}\emph{of Theorem~\ref{thm:hidden}.}
Use the same learner and multiset advice in all experiments. In reference
\(P_0\), put the long delay at \(m+1\), so it expires at \(3m+1\le T\).
On the first \(m\) rounds draw independent fair bits \(X_t\), with losses
\((X_t,1-X_t)\); remaining losses are zero. Put
\(n=\E_0\sum_{t\le m}U_t\). This is the learner's own request count in
expectation, not a budget.

\emph{If \(n\le m^{2/3}\):} In \(P_{\pm}\) give each early bit mean
\((1\pm\epsilon)/2\), with \(\epsilon=m^{-1/3}/4\). Include the learner's
random tape in the observable prefix transcript. Each decision precedes
the bit: a request reveals it at round end, whereas a rejection reveals
only the same expiry notice under all laws. By the KL chain rule,
\[
 \operatorname{KL}(P_0^{\mathrm{obs}}\|P_\pm^{\mathrm{obs}})
   =-\tfrac n2\ln(1-\epsilon^2)\le n\epsilon^2 .
\]
Pinsker bounds each total variation distance by \(1/(4\sqrt2)<1/4\).
Expert 1 is worse in mean by \(\epsilon\) under \(P_+\), expert 2 under
\(P_-\). Compare to the other expert throughout the stream. Averaging,
the expected regret is at least
\[
 \frac{\epsilon}{2}\sum_{t\le m}\{\E_+ x_t(1)+\E_-x_t(2)\}
 \ \ge\ \frac{\epsilon m}{2}(1-2/4)=m^{2/3}/16.
\]
The two masses under \(P_0\) sum to one; expectation of either mass
changes by at most the total variation distance.

\emph{If \(n>m^{2/3}\):} Move the long delay to a uniform
\(J\in[m]\). Keep fair prefix losses. On rounds \(m+1,\ldots,2m\) give a
uniform expert \(I\) loss zero and the other loss one; all later losses
are zero. \(I,J\), the prefix bits, and the learner's tape are independent.
Given \(J=j\), the history through the request decision at \(j\) has
the reference law. Thus the probability of requesting the long round is
\(\sum_{j\le m}P_0(U_j=1)/m=n/m\). On this event its slot is held
through \(2m\); the learner sees no vector from the second block
and the expiry notices reveal nothing about \(I\). The expected excess
against \(I\) in that block is \(m/2\) on a hit and nonnegative on a miss.
The prefix excess against \(I\) is zero in \emph{unconditional}
expectation by freshness of each fair bit; conditioning it on the hit
could select previously observed bits. Hence expected regret exceeds
\(m^{2/3}/2\). In either branch, averaging over the finitely many
oblivious inputs selects one fixed input with the required expected regret.
\end{proof}

\paragraph{Delayed short vectors in Corollary~\ref{cor:commit}.}
In the fair and tilted tests all prefix delays equal \(s\). End the record
just \emph{after} round \(m\)'s deliveries and include the learner's tape.
Given the past and tape, reports, requests and notices add no likelihood
factor. A delivered bit is fresh: no earlier decision saw its value.
Its expected fair-to-tilted log likelihood ratio is \(-\tfrac12\ln(1-\epsilon^2)\).
Thus the exact prefix KL is \(-n_{\mathrm{del}}\ln(1-\epsilon^2)/2\), where
\(n_{\mathrm{del}}=\sum_{i\le m:\,i+s\le m}\PP_0(U_i=1)\le n\).
This record determines every prefix prediction, so the few-request bound still
applies. In the trap test the fair prefix bits are independent of the good
expert \(I\). The trap samples a \emph{start}: its hit probability is \(n/m\),
not \(n_{\mathrm{del}}/m\). For example, let \(m=3\),
\(s=1\) and use the same code for all positive delays. Request at 1,
then at 3 only if the loss bit from round 1 is one. Under the fair reference,
\(n_{\mathrm{del}}=1\) but \(n=3/2\). The trap is hit with probability
\((1+0+1/2)/3=1/2\), although the third vector cannot arrive by round 3.

\section{Why the hindsight rule needs only expiry notices}\label{app:variable}

Fix the whole input and an endpoint \(T\). The age count in \eqref{eq:clock}
is deterministic on this input, even for indices never proposed. Put
\(G=\{i\le T:d_i\le c_i\}\), \(A_t^G=A_t\cap G\). The analysis knows \(G\)
from the start; the learner only needs to classify an index at expiry.
For example, with two experts and delays \((2,0,0)\), the first cap is one.
At predictions 2 and 3, respectively, the counts \(n_t\) are \(1,0\);
the counts \(|A_t|\) are \(1,1\), while \(|A_t^G|\) are \(0,0\).
At endpoint 2 the notice-based set \(S_c\) in Section~\ref{sec:anytime}
is empty: round 1 is long, but its age has not exceeded one. At endpoint
3, \(S_c=\{1\}\) even if no request was made. The cheapest hindsight
set is still empty: \(\sqrt{5\ln 2}<1+\sqrt{3\ln 2}\).
If the first round was requested, the slot is busy at both predictions.

\emph{Exact at one endpoint is different from never retracting a flag.}
Before prediction \(T\), every \(\delta_i\) is known: for \(i<T\),
subtract \(i\) from its notice date, or use \(T-i\) if no notice has
arrived, since then \(i+d_i\ge T\). For the current round, \(\delta_T=0\).
For the inner objective of Theorem~\ref{thm:anytime}, fix \(|S|=k\).
Excluding the \(k\) largest clipped delays leaves the smallest sum;
try all \(k\) to get an exact minimizer. With two experts and delays
\(15,0,0,\ldots\), write \(L=\ln 2\). Excluding a zero wait only raises
the cost, so only \(\varnothing\) and \(\{1\}\) can minimize. At \(T=16\),
\(1+\sqrt{16L}<\sqrt{31L}\); at \(T=64\), \(\sqrt{79L}<1+\sqrt{64L}\).
The unique minimizer changes from \(\{1\}\) to \(\varnothing\), whereas
the clock flags round 1 at prediction 3 and never removes it. Neither
calculation chooses feedback retroactively.

\paragraph{Which part of the earlier skipping rule transfers?}
Algorithm~4 of \citet{ryabchenko2026reduction} tracks every new index.
Before predicting at \(t\), it adds the number still waiting to a counter
(initially zero), then flags and removes each index whose age exceeds the
square root of the updated counter. At round end it removes any indices
that expired. Only the expiry notices enter these steps, not the vectors.
Fix \(T\) for analysis and run their full-delivery model with delays
\(\delta_i=\min(d_i,T-i)\). Clipping moves no notice to a time before
the end of \(T\); hence the decisions about flags through prediction \(T\)
are identical on both streams. Let \(Q^\star\) be their flags and \(d'_i\)
the time to their real or substitute feedback in the clipped model. For
unflagged \(i\), \(d'_i=\delta_i\), so their Theorem~G.1 gives
\[
 |Q^\star|+\sqrt{D_{\overline{Q^\star}}}
 \ \le\ |Q^\star|+\sqrt{\textstyle\sum_i d'_i}
 \ = O\!\left(\min_{S\subseteq[T]}\{|S|+\sqrt{D_{\bar S}}\}\right).
\]
Adding \(\sqrt T\) and using \(\sqrt{T+x}\le\sqrt T+\sqrt x\le
\sqrt{2(T+x)}\) gives a constant-factor comparison for the inner cost of
Theorem~\ref{thm:anytime} at \(K=2\), where \(\ln 2\) is fixed.
Their flags need not be ours: for \(d=(1,2,1,0)\) their counter at
round 4 is four, so age two does not trigger a flag. Our round-2 cap
was one, so \(S_c=\{2\}\). Neither rule can supply an unrequested vector.
With all delays
zero and no requests, the empty set is optimal. The two constant loss
streams \((0,1)\) and \((1,0)\) give identical observations, yet the
learner's expected regrets on them sum to \(T\).

\paragraph{Keep the coins, change the losses.}
The two rules in Section~\ref{sec:anytime} each use independent proposals
on this fixed input. Their means are, respectively,
\[
 a_t=\frac{\mathbf1_{t\in G}}{1+d_t+n_t},\qquad
 a_t=\frac{1}{2(1+\max\{d_t,n_t\})}.
\]
On \(G\), both satisfy \(1/2\le a_t(1+d_t+n_t)\le1\). Fix the
\emph{proposals} on \(G^c\), not the requests. For example, take twelve
zero delays followed by \((2,1,3,0)\) with two experts. At starts 13--15
the caps are two and the service proposal means are \(1/6,1/4,1/8\).
Both short intervals cover the long start at 15. Given \(U_{15}=0\),
the chance that 14 proposed is \(1/4\) if 13 proposed, but \(8/29\) if
13 did not: in the latter case a zero at 14 must be accompanied by a
zero at 15. Fixing \(Z_{15}\) instead leaves both short coins untouched.
The fixed long coins determine a set
\(B\subseteq G\) of starts covered by an earlier positive long proposal.
The short coins remain independent. Let \(U_t^G\) be admission using just
those short coins, with mean \(p_t=a_t\prod_{i\in A_t^G}(1-a_i)\) for
\(t\in G\). The real admission at such a start is
\(\mathbf1_{t\notin B}U_t^G\), so \(p_t\) need not be a real request
probability. Give the short-only process losses
\(v_t=\mathbf1_{t\in G\setminus B}\ell_t\) on the original calendar.
A positive short proposal on \(B\) may still block a later request outside
\(B\); it is the loss, not the proposal, that must be removed.
For example, take two experts, delays \((1,2,0,1,0)\) and service
proposals \((1,1,0,1,1)\). All five caps equal one. Round 1 blocks
the long proposal at 2; that proposal still blocks round 4. The
short proposal at 4 then blocks round 5, even though the real slot
is free. The short-only process admits 4 with loss zero, not 5.

Use \(\widehat p_{s,t}=a_s\prod_{i\in A_s^G\setminus A_t^G}(1-a_i)\)
for a short loss delivered before \(t\). In this product an earlier \(i<s\)
has end in \([s,t)\), so its notice has already arrived. That notice
and its stored \(n_i,c_i\) give both its membership and its mean.
No unexpired index is classified. With these denominators the two
delivered sums agree pathwise: an update on \(G\setminus B\) has the same
vector, admission and expiry in both processes; every other update is zero
or absent. Thus the notice-based short process has the physical predictions,
without the learner ever computing \(B\) or the full \(p_t\).

\paragraph{First use fixed denominators for analysis.}
Write \(g_t=U_t^G v_t/p_t\) on \(G\), zero elsewhere,
\(C_t=\sum_{s\le t}g_s,\ C_0=0\), and
\(x_t^*=H_{\eta_t}(\sum_{s:s+d_s<t}g_s)\).
If \(g_t\ne0\), all earlier short admissions have expired, so
\(x_t^*=y_t:=H_{\eta_t}(C_{t-1})\). This does not require all earlier
proposals to have been admitted. Put
\(F_t(a)=-a^{-1}\ln(K^{-1}\sum_j e^{-aC_t(j)})\).
As in \eqref{eq:weighted},
\[
 \ip{y_t}{g_t}\le F_t(\eta_t)-F_{t-1}(\eta_t)
                  +\tfrac12\eta_t\ip{y_t}{g_t^2}.
\]
Convexity of the log moment-generating function makes \(F_t(a)\)
nonincreasing in \(a>0\). Since \(\eta_t\) is nonincreasing, the differences
sum to at most \(F_T(\eta_T)\le C_T(j)+\ln K/\eta_T\).
Still fixing the long coins, \(\E g_t(j)=v_t(j)\), and on \(G\),
\(\E\ip{y_t}{g_t^2}\le 1/p_t\).

To bound this cost, set \(m=|A_t^G|\). For \(i\in A_t^G\) every earlier
member of \(A_t^G\) is open at \(i\) and of age at most its own cap,
so it counts in \(n_i\). Each later start in \(A_t^G\cup\{t\}\) lies
in \((i,i+d_i]\). Hence \(m\le n_i+d_i\), and
\(\prod_{i\in A_t^G}(1-a_i)\ge(1-1/(1+m))^m\ge1/\mathrm e\)
for \(m>0\); the empty product is one. In particular, a proposal of
probability one has zero delay and cannot be a blocker. Now
\(\sum_t\eta_t n_t\le\sum_i\eta_i z_i\): each counted age is paid
no later than \(i+z_i\) and at rate at most \(\eta_i\).
The full quadratic term is bounded by
\[
 \tfrac12\sum_{t\in G}\eta_t/p_t
 \le\mathrm e\sum_{t\in G}\eta_t(1+d_t+n_t)\le2\mathrm e P .
\]

\paragraph{Replay versus notice weights.}
At \(t\in G\) the potential uses the mean loss of \(x_t^*\) given admission:
\(\E\ip{x_t^*}{g_t}=\E[\ip{x_t^*}{v_t}\mid U_t^G=1]\).
To draw this past, erase the
proposals in \(A_t^G\); call the new admissions \(U_s^{(t)}\). Keep
the original \(p_s\) in this replay. The physical predictor instead uses
the original draws and the notice weights \(1/\widehat p_{s,t}\).
More generally, fix any nonempty \(G\) with independent proposals and
\(p_i>0\) on \(G\). Consider any \(s\in G\) with \(s+d_s<t\), even if never requested.
Put \(J=A_s^G\cap A_t^G,\ r=\prod_{i\in J}(1-a_i)\). Then
\[
 U_s^G=U_s^{(t)}\prod_{i\in J}(1-Z_i),\qquad p_s=r\widehat p_{s,t}.
\]
The coefficient never decreases. With \(q_*=\min_{i\in G}p_i/a_i\)
we have \(r\ge q_*>0\) and \(\E U_s^{(t)}=p_s/r\). Hence
\begin{equation}\label{eq:joint-notice-replay}
 \E[U_s^{(t)}/p_s-U_s^G/\widehat p_{s,t}]
 =1/r-r=(1+1/r)(1-r)\le(1+1/q_*)\sum_{i\in J}a_i .
\end{equation}
This is the whole change: no second correction for the notice weight is
needed. Here \(q_*\ge1/\mathrm e\). The changes all have the same sign, so their
sum bounds the sup norm of the change in past losses fed to Hedge.
Apply the stability inequality of Section~\ref{sec:coupling} at rate
\(\eta_t/4\). A shared blocker requires \(i<s<t\le i+\delta_i\).
Summing, using \(\eta_t\le\eta_i\) and
\(a_i\le1/(1+d_i)\) on \(G\), costs at most
\[
 \frac{1+\mathrm e}{4}\sum_{i\in G}\eta_i a_i\binom{\delta_i}{2}
 \ \le\ \frac{1+\mathrm e}{8}P .
\]

\emph{Why must the learner use the notice weight?} Take two experts and twelve
zero delays, then either \((2,0,0,3)\) or \((3,0,0,2)\). Only loss 14 is
nonzero, \((1,0)\). Under the age service \(c_{13}=2\): round 13 is short
only in the first order. Use the same draws. If \(Q_{13}<2,\ Q_{14}\ge1\) and the thinning
coin at 14 is heads, both runs decline 13 and receive loss 14. Through
prediction 15 their histories agree, even with the common unordered list
(no exact reports). The notice weight is \(4\) in both. The full weights
would be \(24/5\) and \(4\) on this same history. Only the end-of-round
notice at 15 distinguishes the orders.

\paragraph{Return to the actual losses.}
Against the same expert \(j\), restoring the losses outside \(G\setminus B\)
costs at most \(|G^c|+|B|\). Each long round has
\(\eta_i(1+z_i)>1/2\), hence \(|G^c|\le2P\).
A positive long proposal covers at most \(\delta_i\) later starts, whether
or not it was requested. Averaging over the long coins gives
\(\E|B|\le\sum_{i\notin G}a_i\delta_i\le|G^c|/2\) for both rules.
The short calculation is vacuous if \(G\) is empty. Taking the best expert
for the original fixed input gives the claimed \(\ln K/\eta_T+O(P)\).

\subsection{What the first bit alone buys}\label{app:one-bit-hindsight}

With only \(Y_t\) and numbered expiry notices (including declines), one
policy knowing only \(K\) satisfies, for every fixed input, deterministic
endpoint \(T\ge1\) and \(S\subseteq[T]\),
\begin{equation}\label{eq:first-bit-skip}
 \E R_T=O\!\left(\min\{T,\ |S|+
   \sqrt{(T+D_{\bar S})\ln K\, (1+\ln T)}\}\right).
\end{equation}
There is no bound on raw delays. \citet{masoudian2024} adaptively skip
excessive delays in bandits without a tracking limit. Here ignoring a
loss does not release a request. We show why the price of using one bit
multiplies the square root but not \(|S|\).

\paragraph{Thin the yes answers, without restarts.}
Let \(\rho_t=8(1+\lfloor\log_2 t\rfloor)\) and \(X_0=2\Lambda\rho_1\).
Use a clock local to this policy:
\[
 \eta_t=\Lambda/X_{t-1},\qquad
 \tilde c_t=\lfloor X_{t-1}/(2\Lambda\rho_t)\rfloor,\qquad
 X_t^2=X_{t-1}^2+\Lambda\rho_t(1+\tilde n_t),
\]
where \(\tilde n_t\) counts earlier unexpired indices of age at most
their own \(\tilde c_i\). These are not the service's \(n_t,c_i\).
No count is sent to the service. Keep each yes with independent probability
\(1/\rho_t\), even when busy. Admit by \eqref{eq:admit}. Keep only
losses delivered within their start's cap. Predict by Hedge at rate
\(\eta_t\) using the notice weights \eqref{eq:known-weight} on short
deliveries, as above. Thinning limits how many proposals can block the
same round without using a second answer.

\paragraph{Sampling and the cost of discarded losses.}
On a fixed stream, the proposals are independent with means
\(a_i=1/[\rho_i(1+d_i)]\). For \(i\in A_t\) we have \(d_i\ge t-i\).
The indices \(i<t/2\) contribute at most \(1/\rho_1\) to the sum of
blocking probabilities. For \(i\ge t/2\), \(\rho_t\le2\rho_i\) and the ages
are distinct, so
\[
 \sum_{i\in A_t}a_i\le 1/\rho_1+
 (2/\rho_t)\sum_{k=1}^{t-1}(1+k)^{-1}
 \le 1/8+2\ln(t)/\rho_t<1/2 .
\]
Put \(z_i=\min(d_i,\tilde c_i)\), \(P'=\sum_i\rho_i\eta_i(1+z_i)\)
and \(G=\{i:d_i\le\tilde c_i\}\). As in Appendix~\ref{app:variable},
fix the proposals outside \(G\). Zero the losses, not the proposals, of
short starts that they cover. In the short-only calculation
\(p_i/a_i=\prod_{j\in A_i\cap G}(1-a_j)\ge1/2\) for \(i\in G\).
A notice supplies \(d_i\), so the learner can determine membership in
\(G\) and compute \(a_i\) at expiry. Thus the masked and physical delivered
sums agree pathwise with the same notice weights, even when a discarded
long proposal was itself blocked.

The variable-rate potential costs \((\ln K)/\eta_T\) plus
\(\sum_{i\in G}\eta_i/(2p_i)\le P'\). For \(G\ne\varnothing\),
apply \eqref{eq:joint-notice-replay} with \(q_*\ge1/2\).
At most \(\binom{\delta_i}{2}\) pairs share short blocker \(i\),
and \(\eta_t\le\eta_i\) at each such target. The comparison costs at most
\((3/4)\sum_{i\in G}\eta_i a_i\binom{\delta_i}{2}\le P'\).
Restoring the original losses costs at most one per long start plus one
per short start it masks. The expected latter count is at most
\(\sum_{i\notin G}a_i\delta_i\le |G^c|/8\).
For \(i\notin G\), \(\rho_i\eta_i(1+\tilde c_i)>1/2\), so
\(|G^c|\le2P'\). This bounds expected regret against the same expert
throughout by \((\ln K)/\eta_T+O(P')\).

\paragraph{Count the wait without knowing tomorrow's rate.}
Unlike the early age rule, this clock can have \(\tilde n_t>\tilde c_t\):
for \(K=2,\ d_1=1\), round 2 has \(\tilde c_2=0\) but still counts
round 1, whose stored cap was one. Instead use \(\tilde c_i\le i\):
since \(1+\tilde n_u\le u\) and \(\rho_u\le\rho_i\) for \(u<i\),
\[
 (X_{i-1}/(2\Lambda\rho_i))^2\le1+i(i-1)/(8\Lambda\rho_i)\le i^2 .
\]
Throughout \(i\le t\le i+\tilde c_i\) we have \(\rho_t\le2\rho_i\).
Every age counted at \(t\) is at most
\(\tilde c_i\le X_{t-1}/(\Lambda\rho_t)\); distinct ages therefore give
\(\tilde n_t\le X_{t-1}/(\Lambda\rho_t)\). Hence
\[
 X_t-X_{t-1}\le\frac{\Lambda\rho_t}{2X_{t-1}}+\tfrac12\le\rho_t,
 \qquad X_t/X_{t-1}\le\sqrt3 .
\]
For the ratio use \(X_{t-1}^2\ge\Lambda t\rho_1\ge\Lambda\rho_t\)
and \(X_{t-1}\ge1\). Summing the increments over at most \(\tilde c_i\)
steps gives \(X_{t-1}\le X_{i-1}+2\rho_i\tilde c_i\le2X_{i-1}\)
while the age is counted. Thus \(\rho_i\eta_i\le2\rho_t\eta_t\) there.
For wait steps beyond \(T\), each affected start costs at most
\(\rho_i\eta_i\tilde c_i\le1/2\); there are at most
\(1+X_{T-1}/(2\Lambda\rho_1)\) such starts because their distance from
\(T\) is less than their cap. Summing on the calendar gives
\[
 P'\le2\sum_{t\le T}\rho_t\eta_t(1+\tilde n_t)+O(X_T)=O(X_T).
\]
Each summand is \((X_t-X_{t-1})(1+X_t/X_{t-1})\).
Also \((\ln K)/\eta_T\le X_T\).

Finally group the very same clock increments by start. For
\(m_i=\min(d_i,\tilde c_i,T-i)\), double counting gives
\[
 X_T^2=X_0^2+\Lambda\sum_{t=1}^T\rho_t+
               \Lambda\sum_{i=1}^T\sum_{h=1}^{m_i}\rho_{i+h}.
\]
The waiting charge for \(i\notin S\) is at most \(\Lambda\rho_T\delta_i\).
For \(i\in S\), \(i+h\le2i\) gives a total charge of at most
\(2\Lambda\rho_i\tilde c_i\le X_{i-1}\). This proves
\(X_T^2\le X_0^2+\Lambda\rho_T(T+D_{\bar S})+|S|X_T\).
Solving gives \(X_T\le |S|+X_0+\sqrt{\Lambda\rho_T(T+D_{\bar S})}\).
For \(\Lambda\le T\) the root absorbs \(X_0\); otherwise use \(R_T\le T\).
This proves \eqref{eq:first-bit-skip} without using \(T\) or \(S\).

\paragraph{Where the bounds match.}
On \(\mathcal H_T\) with two experts, \eqref{eq:first-bit-skip} gives
\(O(\sqrt{T\ln(2T)})\) with either late bit, an early total bit, or none:
ignore the second answer. The age rule of Theorem~\ref{thm:anytime} gives
\(O(\sqrt T)\) with an early age bit. Appendix~\ref{app:padded} matches
all these rates on one law in the class. We do not claim matching bounds
on each individual schedule, for every exception budget, or in each
fixed scale class using this particular first-bit policy.

\section{Must the two answers use the same cutoff?}\label{app:partial}

In this appendix every decision is followed by the exact duration. Take
\(s=\lfloor\log_2(T+1)\rfloor\), so there is no additional restriction on scales.
On each round draw independent cutoffs \(Q,Q'\) with tail \(S(k)=1/(1+k)\)
for integers \(k\ge0\), and independently draw a switch \(I\) with
\(\PP(I=1)=\rho\). Use fresh draws across rounds. Send
\(Y=\mathbf1\{Q\ge d_t\}\). To produce \(W\), test whether \(Q\)
reaches \(\sigma_t=|A_t|\) if \(I=1\); otherwise test \(Q'\).
The learner knows \(\rho\), not the switch or either cutoff.
Changing \(\rho\) preserves the law of each bit separately. Fixing
\(\rho\) and changing delivery time preserves the pair on every draw.

Write \(L=\ln(2T)\). With two experts, one slot, public \(T\) and
raw total delay at most \(T\), the minimax expected regrets satisfy
\[
 R_{\mathrm{early}}(T,\rho)=\Theta\!\left(\sqrt{\frac{T}{\rho+1/L}}\right),
 \qquad R_{\mathrm{late}}(T,\rho)=\Theta(\sqrt{TL}).
\]
The constants are uniform over \(\rho\in[0,1]\), even when \(\rho\)
depends on \(T\). The bounds hold with or without the unordered delay
list. Early delivery improves the rate by a factor of order
\(\sqrt{1+\rho L}\): at most a constant for \(\rho=O(1/L)\).
It gives order \(\sqrt T\) for \(\rho\) bounded away from zero.

\paragraph{Using the early answer.}
Propose on a fresh fair coin if both answers are one, even if busy.
On a fixed input the counts are fixed, so proposals are independent.
With \(d=d_t,\ \sigma=\sigma_t\), their means satisfy
\[
 a_t=\tfrac12\{\rho S(\max\{d,\sigma\})+(1-\rho)S(d)S(\sigma)\},
 \qquad \rho/2\le (1+d+\sigma)a_t\le1 .
\]
For the lower bound keep the shared term. For the upper bound both
branches have joint yes probability at most \(S(h)\), where
\(h=\max\{d,\sigma\}\) and \(1+d+\sigma\le2(1+h)\).
The report after each decision gives \(d\) in time to compute the
weight. For \(\rho>0\), Theorem~\ref{lem:calibration} gives
\(\mathfrak P_T=O(T/\rho)\). Ignoring \(W\) instead gives
\(O(TL)\) by Appendix~\ref{app:private}. Select the rule and its
step size before play using \(T,\rho\), choosing the latter rule
when \(\rho\le1/L\). This proves the early upper bound.

\paragraph{Why an independent comparison cannot replace a shared one.}
Use the public list and finite input family of Appendix~\ref{app:private}
at \(s=\lfloor\log_2(T+1)\rfloor\), with both bits early. In the
three-branch law set \(a=S(M)(\rho+1/\harm)\) before play. Fix block
\(b\) and position \(j\). Compare a regular
block, one conditioned on a mark at \(j\), and a trap at \(j\). Their
current delays are \(k_j,\ M,\ A\), respectively, with \(k_j\le M\le A\).
The rounded regular block gives \(\harm=\sum_{j=1}^m S(k_j)=\Theta(L)\).
Use the same fair previous blocks, regular prefix and learner's tape.
The history through prediction, occupancy and \(\sigma_t\) agree.
Use the same fresh \(I,Q,Q'\): this keeps \(W\), but not necessarily
\(Y\), identical. Split the probability of requesting the mark into three parts.

\emph{(1) Independent cutoff, first answer yes.}
Let \(b_j\) be the regular experiment's probability of an actual
request together with \(I=0,Y=1\). This includes the switch probability;
the learner never sees the switch. On this branch
\(W\) uses only \(Q'\) and the past count. Given that past, the request
response to \((1,W)\) does not depend on \(Q\). Replacing \(k_j\)
by \(M\) therefore multiplies \(b_j\) by \(S(M)/S(k_j)\), including
when \(b_j=0\). All regular intervals in the block overlap, so
\(\sum_j b_j\le1\). With the mark weights \(w_j=S(k_j)/\harm\)
the mean contribution is at most \(S(M)/\harm\). This sums ordinary
request probabilities, each over its own history, not a bound for
each possible prefix.

\emph{(2) Shared cutoff, first answer yes.}
Even if the learner always requests on this event, its probability
at a mark is at most \(\rho S(M)\).

\emph{(3) First answer no, either cutoff.}
A no at the mark means \(Q<M\le A\), so the trap also gives a no.
On the coupled history both answers, and hence the decision, agree.
The event of requesting a mark on a no is contained in the event of
hitting the trap. Average over a uniform block and a position of weight
\(w_j\); the contribution on a no is at most the trap-branch hit
probability \(q\).

Let \(n\) be the expected number of actual requests at marks in the
fair experiment with \(N=\lfloor T/(16M)\rfloor\) blocks. The three
parts give
\[
 n\le N\{S(M)(\rho+1/\harm)+q\}.
\]
For the test, include the switches and both cutoff tapes in the
analyst's initial data in Appendix~\ref{app:private}. Their law is
unchanged by tilting. Stop at the uniformly sampled mark's prediction:
only earlier deliveries of marked losses contribute. Thus
\eqref{eq:marked-prediction-kl} holds with \(\E_0 N_{\mathrm{del}}(\tau)\le n\).
Take \(\beta=\rho+1/\harm\). The two cases and fixed-input extraction in
Appendix~\ref{app:private} give expected regret at least \(\sqrt{T/\beta}/(48\sqrt{96})\)
without dividing by \(\rho\). As \(\harm=\Theta(L)\) on this class,
this proves the early lower bound, including \(\rho=0,1\). For
\(T<2^{16}\), \(L\) is bounded and the zero-delay fair-loss test suffices.
In particular the early regret lower bound and \eqref{eq:signal-cost}
force a quadratic cost of order at least \(T/(\rho+1/L)\) without
advice; choosing between the two rules before play attains that order. This conclusion is for
this service, not for arbitrary pairs of bits with a given correlation.

\paragraph{Simulating a late answer.}
Decide using \(Y\). Once \(d_t\) is reported, even on a decline, flip
an independent switch with the stated probability. On its shared branch
draw from the law of \(Q\) given \(d_t,Y\) as in Appendix~\ref{app:cutoff};
on the other branch use a fresh independent cutoff. Compare the draw
with \(\sigma_t\). Given \(Y\), neither the past nor the current
decision on a fixed input reveals more about the fresh draws. This
reproduces the law of \(W\) and thus of the policy's future predictions
and requests. Conversely a late policy may ignore \(W\). The late
minimax regret therefore equals that of the private-bit problem.
When \(\rho=0\), the learner can even generate \(W\) \emph{before}
the decision: the past reports already give \(\sigma_t\), and
\(W\) is then an independent Bernoulli draw of mean \(S(\sigma_t)\)
given the past and \(Y\).

\section{When exact durations are learned at expiry}\label{app:notices}

Theorem~\ref{thm:anytime} covers the early age count. We prove the other
upper bounds of Theorem~\ref{thm:private}: the early total count and either
late count. Notices identify still-open proposals without giving their end dates.

\paragraph{Weight a delivered loss with what is known now.}
Start with an empty slot and record. Fix the input and a set of starts \(G\)
with independent proposals of means \(a_i\). Suppose a notice identifies
membership in \(G\) and the mean of each member.

Write \(A_s^G=A_s\cap G\), \(p_s=a_s\prod_{i\in A_s^G}(1-a_i)>0\), and \(U_s^G\)
for admission using only proposals in \(G\). For a delivered \(s\in G\) compare
two denominators at prediction \(t>s+d_s\):
\begin{equation}\label{eq:known-weight}
 \widehat p_{s,t}=a_s\prod_{i\in A_s^G\setminus A_t^G}(1-a_i),
 \qquad
 p_s=\widehat p_{s,t}\prod_{i\in A_s^G\cap A_t^G}(1-a_i).
\end{equation}
Scan expired indices \(i<s\) and include eligible ones whose end is at least \(s\).
No unexpired index is tested for membership. For \(s,t\in G\)
with \(s+d_s<t\), \(\widehat p_{s,t}=\PP(U_s^G=1\mid U_t^G=1)\):
conditioning removes just the shared blockers, as in \eqref{eq:delete}.
Before deciding at \(t\), apply \(H_\eta\) to the sum of delivered losses divided
by their current \(\widehat p_{s,t}\), whether or not a request follows.
For the early total count, take eight zero delays followed by \((2,0,0,0)\).
Rounds 9--12 lie in one phase of the policy below. If round 10 is admitted,
its weight at prediction 11 is \(4\). By prediction 12 index 9 has expired,
so the weight becomes \(4/(1-1/6)=24/5\). Freezing it at delivery misses this change.

\emph{If only requests signal expiry.} Keep both early age bits, but no exact
reports. Take delays \((0,0,1)\) or \((1,0,0)\) and two experts with loss
\((1,0)\) on round 2 only. Both orders allow the same history: two yeses
on each of rounds 1 and 2, coins tails then heads, and only round 2
requested and delivered. Even the unordered delay list agrees. In the first
order \(n_2=0,\ \widehat p_{2,3}=1/2,\ V_2=6\). In the second \(n_2=1\):
the declined index 1 covers round 2, so \(\widehat p_{2,3}=(1/4)(1-1/4)=3/16,\ V_2=7\).
Theorem~\ref{thm:anytime}'s rule puts weight \(1/(1+\exp(\eta_3/\widehat p_{2,3}))\)
on expert 1, with \(\eta_3=1/\sqrt{V_2}\). It cannot make both predictions
from this one history. This is not a regret lower bound for other rules.

For nonempty \(G\) put \(q_*=\min_{s\in G}p_s/a_s>0\). Fix losses
\(v_s\in[0,1]^K\) on \(G\), zero elsewhere. Use the fixed-denominator
potential of Appendix~\ref{app:variable} at constant rate \(\eta\):
the update is \(U_s^Gv_s/p_s\) on \(G\), zero elsewhere, and a new
admission implies all earlier admissions have expired. This costs
\((\ln K)/\eta+(\eta/2)\sum_{s\in G}1/p_s\). To pass from its prediction
given \(U_t^G=1\) to the actual notice-based prediction, apply
\eqref{eq:joint-notice-replay} once at each \(t\in G\). Each shared
index occurs only for \(i<s<t\le i+\delta_i\); Hedge stability costs
\(\eta/4\) times the change in past losses. The resulting expected
excess on \(G\) over any fixed expert is at most
\begin{equation}\label{eq:notice-cost}
 \frac{\ln K}{\eta}+\frac{\eta}{2}\sum_{s\in G}\frac1{p_s}
 +\frac{\eta}{4}(1+q_*^{-1})\sum_{i\in G}a_i\binom{\delta_i}{2}.
\end{equation}
Since \(1+q_*^{-1}\le2q_*^{-1}\), only the replay term grows, by at most
a factor of two relative to the quadratic bound in \eqref{eq:proposal-cost}.
The comparison does not assume that a loss estimate is unbiased at delivery.
The learner uses only notices. An empty \(G\) costs zero.

\paragraph{One policy for every endpoint.}
For the early total count and for the late policy, use a clock computed
\emph{before} prediction \(t\):
\[
 M_t=t+\sum_{u=1}^t\sigma_u
     =t+\sum_{i\le t}\min(d_i,t-i).
\]
Elapsed waiting time is observable \citep[Sec.~4.3]{zimmert2020}.
\citet[Sec.~4, Cor.~1]{bistritz2022} already double time and accumulated
missing feedback and count starts unfinished at an endpoint. Here discarding
old feedback does not release its slot: we must pay for the rounds spent waiting.
Let \(L\) be the least power of two at least \(M_t\). For the early total
count set \(H=1\). For the late policy let \(b_t^{\mathrm{seen}}\) count the
positive scales seen in notices through round \(t-1\); take the least
power of two \(H\ge\max(1,b_t^{\mathrm{seen}})\). The pair \((L,H)\) determines
a phase. When it changes, discard old proposals and losses, but wait for
any old request through its real delivery round. While waiting, predict
uniformly, decline and continue reading notices.

Once free, start the active part with an empty record. Use Hedge with
\(\eta=1/\sqrt{LH}\). Draw proposals even while busy, and admit only
if no earlier positive proposal from the active part is still open.
For the early total count, propose if both bits are one and a fresh fair coin
lands heads. For the late policy keep each yes to the first bit with independent
probability \(1/(4H)\); ignore the second bit. Their proposal means are
\[
 a_i^{\mathrm{early}}=1/[2(1+\max\{d_i,\sigma_i\})],\qquad
 a_i^{\mathrm{late}}=1/[4H(1+d_i)] .
\]
All early starts are eligible. A late start is eligible if its delay is zero or
its scale was seen \emph{before that start}. At expiry, the stored count or level
and first notice times give eligibility and the mean. Use \eqref{eq:known-weight}
for a delivered eligible loss \(s\) at prediction \(t\): multiply over eligible
starts \(i<s\) in this active part with \(s\le i+d_i<t\). Each has sent its notice.

\emph{Analyze one phase.} Fix the input and a deterministic endpoint \(T\).
Boundaries depend only on notices, not on requests. Given the history
before the fresh draw at phase start \(v\), the identity of any old request fixes when it
returns on this input. The active suffix \(I\) through the last round
\(e\) of this phase (or \(T\), if earlier) is thus fixed, possibly empty.
In the proof only, let \(G\) be the eligible \(i\in I\) with \(i+d_i\le e\).
Fix the proposals on \(F=I\setminus G\); the remaining coins are still
independent. Write \(B\subseteq G\) for starts covered by a positive
proposal from \(F\). As in Appendix~\ref{app:variable}, a real admission
at \(s\in G\) is \(\mathbf1_{s\notin B}U_s^G\). Use losses
\(v_s=\ell_s\mathbf1_{s\notin B}\), retaining even the proposals on \(B\).
Why may the proof use a future phase end? Every loss or denominator factor
used at \(t\in I\) has expired strictly before \(t\le e\). For those indices
membership in \(G\) means exactly eligibility. Thus the delivered sums agree
on every path. An eligible loss due at the end of \(e\) belongs to \(G\):
the potential may count it, but no prediction in this phase uses it.

All waits in \(G\) have elapsed: \(\sum_{i\in G}(1+d_i)\le M_e\le L\).
For the early rule, restricting to \(G\) only removes blockers. The clique
bound gives \(q_*\ge1/\mathrm e\), and
\(\sum_{i\in G}1/p_i\le2\mathrm e\sum_{i\in G}(1+d_i+\sigma_i)\le4\mathrm e L\).
For the late rule, at most \(H\) positive scales occur in \(G\): all were
seen by the last prediction. At scale \([u,2u)\), open indices have
distinct ages from 1 to \(2u-1\); each contributes at most
\(1/[4H(1+u)]\) to the blocking probability. Thus \(q_*\ge1/2\) and
\(\sum_{i\in G}1/p_i\le8HL\).
Both rules have \(a_id_i\le1/2\), giving
\(\sum_{i\in G}a_i\binom{\delta_i}{2}\le L/4\).
Equation~\eqref{eq:notice-cost} costs \(O(\sqrt{LH})\) against any fixed
expert for the masked losses (zero cost if \(G\) is empty).
Restoring losses costs at most \(|F|+|B|\); averaging the coins on \(F\)
gives \(\E[|B|\mid\text{phase-start history}]\le\sum_{i\in F}a_id_i\le |F|/2\).

\emph{Unfinished and new-scale starts.}
If \(k\) starts in \(I\) finish strictly after \(e\), the numbers \(e+1-i\)
for those starts are distinct positive integers. Their sum is at most
\(M_e\): one for each start, and \(e-i\) waiting steps already spent.
Thus \(k\le\sqrt{2L}\), however large the unreported durations are.
Late phases can also discard starts that finish by \(e\) but had a new
positive scale. Count these once over the entire run. If \(j\) is the
first start at scale \([u,2u)\), every start at that scale before its
first notice is in \([j,j+d_j]\), at most \(2u\) positions.
Of these, at most \(\eff/u\) can finish by \(T\), since each such start
contributes at least \(u\) to \(\eff\). Summing \(\min(2u,\eff/u)\)
over dyadic \(u\) gives \(O(\sqrt{\eff})\) by splitting at \(\sqrt{\eff}\);
for \(\eff=0\) there are none.

\emph{A real request crossing a boundary.}
The unconditional probability that \(i\in A_v\) was requested is at most
\(1/[2(1+d_i)]\): it needs a fresh positive proposal, even if the active
suffix was random. Its residual wait, including the delivery round, is
at most \(d_i\). Thus the expected wait in this phase is at most
\(|A_v|/2\le\sqrt{2M_v}/2\): the distinct positive ages \(v-i\) sum
to at most \(\sum_{u\le v}\sigma_u\). We have not conditioned this bound
on the slot being busy. One request may be charged at several boundaries.

Sum against the same expert throughout. At each boundary \(LH\) at least
doubles, so the phase costs form a geometric sum. Including the new-scale
cost, the early total-count and late bounds are, respectively,
\[
 O\bigl(\sqrt{M_T}\bigr),\qquad
 O\bigl(\sqrt{M_T(1+b_T^{\mathrm{seen}})}\bigr).
\]
Since \(M_T=T+\eff\), \(\eff\le D\le T\) and \(b_T^{\mathrm{seen}}\le s\)
give Theorem~\ref{thm:private}. This comparison holds at each deterministic
endpoint; it is not a guarantee at a stopping time chosen from observed losses.

\paragraph{What transfers.}
The upper bounds do not use immediate reports. The lower bounds use one
public list even \emph{with} reports (Appendices~\ref{app:private} and~\ref{app:cutoff}).
Removing reports can only restrict the learner.

\paragraph{A late bit can change the next request.}\label{app:late-value}
Now omit exact reports but keep every expiry notice. Let \(S=(1,2,0,0,1)\)
and \(L=(1,1,2,0,0)\) be the delay orders, with public odds \(1:5\).
Both experts lose zero on rounds 1 and 2. Pick the good expert uniformly,
independently of delays and cutoffs. On rounds 3--5 it loses zero and the other loses one. Declining the first two
requests costs no information: any vector they could return is known,
and their expiry notices arrive anyway. Either count is one at rounds 2 and 3.
If we skip round 3, requesting round 4 gives the best possible mean regret,
\(1\), in either order. Requesting round 3 instead costs \(1/2\) on \(S\)
and \(3/2\) on \(L\): until that vector arrives, no observation identifies
the good expert. Thus request on round 3 if the posterior odds favor \(S\).

The notices through round 2 are identical. With only \(Y_2,Y_3\), the
largest likelihood ratio for \(S\) over \(L\) is
\((\tfrac23/\tfrac12)(1/\tfrac13)=4\), too small to reverse odds of \(1:5\).
With a late bit, \((Y_2,W_2)=(0,1)\) certifies \(S\): the cutoff is one
and \(d_2=2\). This event has probability \((1/6)(1/2-1/3)=1/36\).
The other round-2 pairs, \((1,1)\) and \((0,0)\), are no likelier on \(S\)
than on \(L\); even a third-round yes multiplies their odds by only three.
If both bits arrive early, \((Y_3,W_3)=(1,0)\) also certifies \(S\).
It has probability \(1/12\) and overlaps the first certificate with
probability \(1/72\), by fresh cutoffs conditional on \(S\).
No other third-round pair has likelihood ratio above three.
Each certificate saves \(1/2\) relative to skipping, counted only once.
The optimal regrets with the second bit absent, late and early are therefore
\(1,\ 71/72,\ 137/144\). With exact reports, \(d_2\) already identifies the
order: all three values are \(11/12\). These are values on one public law,
not different minimax rates.

\clearpage
\section{Does the exact cutoff law matter?}\label{app:tails}

Table~\ref{tab:timing-count} uses \(p_0(k)=1/(1+k)\). Suppose instead that
the service uses a nonnegative integer cutoff with known tail \(p(k)=\PP(Q\ge k)\), still drawing
one fresh cutoff per round and using it for both answers. Fix constants
\[
  0<b_-\le1\le b_+,\qquad
  b_-p_0(k)\le p(k)\le b_+p_0(k)\quad(k=0,1,\ldots),
  \qquad \kappa=b_+/b_- .
\]
Every rate in the table is unchanged, up to factors depending only on
these constants. For each row, even the public distribution of losses
and delays can be chosen once for the whole class of tails. The learner
may know its \(p\) and the envelope; it need not estimate either.
For instance \(p(k)=2^{-\lceil\log_2(1+k)\rceil}\) is constant over long
stretches. Individual durations may have zero mass.

\paragraph{Upper bounds: thin before the decision, weigh after expiry.}
Keep the clocks, age limits and phase boundaries in
Section~\ref{sec:anytime} and Appendices~\ref{app:one-bit-hindsight}
and~\ref{app:notices}. In each service rule keep a proposed round with
an additional independent probability \(1/b_+\). With both bits early
this gives mean \(a=p(\max\{d,h\})/(2b_+)\); the scale-based late rule
has \(a=p(d)/(4Hb_+)\) in its active phase, and the first-bit hindsight
rule has \(a=p(d)/(\rho_t b_+)\). No rule needs \(d\) to flip this coin.
At expiry the notice supplies \(d\), so the learner can compute the
actual mean from its stored count or level when it weights a loss.

Let \(a_i^0\) be the corresponding formula with \(p_0\) and no
extra thinning, evaluated on the \emph{same} interval and levels.
Then \(a_i^0/\kappa\le a_i\le a_i^0\). On any retained set \(G\),
the no-blocker product \(q_i=\prod_{j\in A_i\cap G}(1-a_j)\) is at
least its old bound. Thus \(1/(a_iq_i)\) costs at most \(\kappa\)
times as much. The replay bound uses a sum of terms proportional to
\(a_i\binom{\delta_i}{2}\) and an inverse no-blocker product; neither
upper bound increases. A discarded proposal still masks at most
\(\delta_i\) starts, and an old request can cross a phase boundary only
if its start proposed. Their expected charges use the same upper
bounds on \(a_i\) as before. The remaining clock sums just count elapsed
ages. For the restarted rule this reasoning is applied after fixing its
own phase-start history and hence its active suffix, as in
Appendix~\ref{app:notices}. It does not assert that two services produce
the same requests or ordered regrets. This proves the four upper bounds
in each row, without exact reports.

\paragraph{Lower bounds: do not reweight the positions of the marks.}
Use the lists, blocks and branches of Appendices~\ref{app:private}
and~\ref{app:padded}. In both rows keep
\[
 H_0=\sum_j p_0(k_j),\qquad w_j=p_0(k_j)/H_0 .
\]
In the first row publish \(a=\kappa p_0(M)/H_0\); in the second publish
\(a=2\kappa p_0(M)/H_0\). In each case the loss tilt is
\(\epsilon=1/(4\sqrt{1+2Na})\). Thus neither mark positions nor loss
biases are tuned to the individual service. The two rows still use
different input distributions.

For the first-bit test let \(u_{bj}\) be the response to a forced yes
averaged over the matched regular history at position \(j\), as in
Lemma~\ref{lem:harmonic}. Overlap gives \(\sum_j p(k_j)u_{bj}\le1\).
Since \(w_j\le p(k_j)/(b_-H_0)\), the chance of requesting the random
mark on a yes is at most \(p(M)/(b_-H_0)\le a\).
On a no, the same cutoff gives a no on the longer trap;
the two responses agree up to commitment. The trap hit probability
\(q\) therefore pays for the mean no contribution, even for a policy
that requests on a no. We have \(n\le N(a+q)\) requested marks in mean.

For the second row, even a learner with an early total count has
\(h\ge B=m^3>M=m^2\) on the blocks. A mark gives the pair \((1,0)\)
with probability \(p(M)-p(h)\). On each matched history,
\[
 p(M)-p(h)\ \le\ \frac{p(M)}{p(k_j)}[p(k_j)-p(h)],
 \qquad w_j\frac{p(M)}{p(k_j)}\le\frac{\kappa p_0(M)}{H_0}.
\]
The bracket is \(\PP(k_j\le Q<h)\), the regular probability of that
pair. The right side of the first inequality minus the left is
\(p(h)[1-p(M)/p(k_j)]\ge0\). Multiply the inequality by the pair's
request response and integrate over that position's past. The sum of
these regular request probabilities is at most one, by overlap.
No division by the bracket is needed: the argument also covers a pair
that never occurs. The other yes pair has probability
\(p(h)\le b_+p_0(B)\le\kappa p_0(M)/H_0\), since \(H_0(1+M)\le1+B\).
Together these give the stated \(a\). A no at the mark is still a no at
the trap with the same second bit: the count depends only on the past.
Thus \(n\le N(a+q)\) here too.

Now the two cases in Appendix~\ref{app:private} apply with
\(\beta=(1+M)a\): either the trap is too costly or the requested marks
cannot reveal the tilt. This gives a lower bound proportional to \(\sqrt{T H_0/\kappa}\)
on the hard cells (use \(\lfloor T/2\rfloor\) for the padded blocks).
The fair branch still gives order \(\sqrt T\) for every policy, and
the same small-parameter fallback applies. With reports, the late bit
can be generated after commitment from the actual law of \(Q\) given
\(d,Y\), on every event of positive probability. Without reports a
learner has fewer options. This proves the lower bounds on the same
input law per row for every \(p\) in the envelope.

\paragraph{A fixed upper limit gives a different answer.}\label{par:tail-cap}
Suppose \(Q\le U\) almost surely, with integer \(U\ge0\) fixed as \(T\)
grows. Give the learner even \(Q,Y\) before commitment and exact reports
afterwards. The fixed code \(f(d)=\min\{d,U+1\}\) can simulate this
stronger service on each fixed input: draw its \(Q\), test \(f(d)\le Q\),
and compute the second bit from past notices. Copy all requests and
deliveries. In the fixed-code proof of Corollary~\ref{cor:commit},
use the short duration \(U+1\) and the long one \(2m\), with
\(m=\lfloor T/\max\{4,U+3\}\rfloor\). For large \(T\) these durations
have the same code. Their public list costs \(m(U+3)\le T\) and uses at
most two positive scales. The lower bound \(\Omega_U(T^{2/3})\)
therefore transfers even to the stronger service. Ignoring both bits
gives the matching upper bound on \(D\le T\) at a public horizon.
Thus all four timing/count combinations have the same worst-case order
on the class with at most two scales. This says nothing about caps growing
with \(T\), or about equality on every particular input distribution.
For example, give \(Q=0,1,2\) probabilities \(1/2,1/6,1/3\). In
the five-round experiment of Appendix~\ref{app:toy-law}, every tested
threshold is at most two. The optimal early and late values therefore
remain \(19/20\) and \(1\), despite the fixed upper limit.

\end{document}